\documentclass{egpubl}
\usepackage{eurovis2027}

\SpecialIssueSubmission
\usepackage{arxiv} %
\CGFccby
\usepackage[T1]{fontenc}
\usepackage{dfadobe}

\usepackage{cite}  %
\BibtexOrBiblatex
\electronicVersion
\PrintedOrElectronic
\ifpdf \usepackage[pdftex]{graphicx} \pdfcompresslevel=9
\else \usepackage[dvips]{graphicx} \fi

\usepackage{egweblnk}

\usepackage{amsmath}                   %
\usepackage{amssymb}                   %
\usepackage{booktabs}                  %
\usepackage{todonotes}
\usepackage{paralist}                  %
\usepackage{float}
\usepackage{xspace}
\newcommand{\sgdmds}{SGD-MDS\xspace}     %
\newcommand{\fullsgd}{Full-SGD\xspace}   %
\newcommand{\blocksgd}{Block-SGD\xspace} %
\newcommand{\pairsgd}{Pair-SGD\xspace}   %
\usepackage{algorithm}                 %
\usepackage[noend]{algpseudocode}                     %

\graphicspath{{../}{../figures/}{figures/}}

\title[MDS by SGD]%
      {Multidimensional Scaling by Stochastic Gradient Descent}

\author[D. Hangan, S. Kobourov, J. Miller]
{\parbox{\textwidth}{\centering Daniel Hangan, %
        Stephen Kobourov,\orcid{0000-0002-0477-2724}
        and Jacob Miller\orcid{0000-0002-0567-785X}
        }
        \\
{\parbox{\textwidth}{\centering Technical University of Munich
       }
}
}

\begin{document}

\teaser{
  \centering
  \vspace{-0.5cm}
  \includegraphics[width=\linewidth]{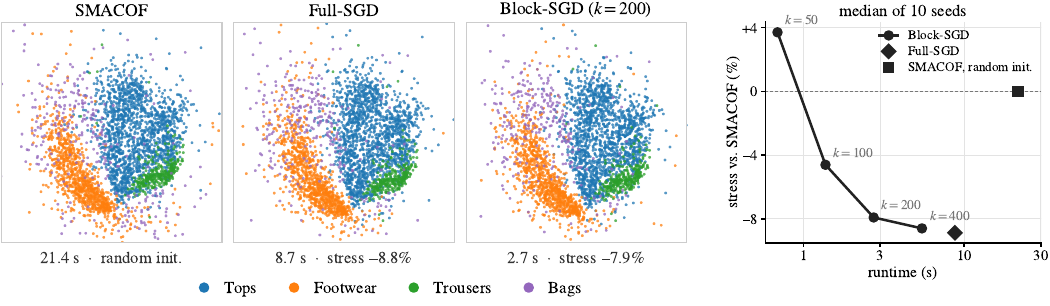}
  \caption{Fashion-MNIST ($N = 3{,}000$, $D = 784$) embedded by SMACOF (random init.), \fullsgd and \blocksgd ($k = 200$), aligned to SMACOF; panels give runtime and stress relative to SMACOF's median. Right: medians over ten seeds, with \blocksgd at $k = 50$--$400$. From $k = 100$ \blocksgd beats SMACOF's stress; at $k = 200$ it takes $2.7$\,s against $21.4$\,s, similar stress at a third of its runtime.}
  \label{fig:teaser}
}

\maketitle
\begin{abstract}
   Metric multidimensional scaling (MDS) is among the most widely used dimensionality reduction techniques, yet standard implementations still minimize stress using SMACOF, a full-batch majorization algorithm whose per-iteration time and memory costs are quadratic in the number of points. Stochastic gradient descent (SGD) offers a natural alternative that can reduce runtime and help avoid poor local minima, but no widely used MDS implementation takes advantage of it. We first develop SGD stress minimization for metric MDS of vector data and show that it matches or improves on the embedding quality of SMACOF while running substantially faster. Because a full sweep over all pairs remains quadratic, we then introduce a budgeted variant that performs a fixed, linear number of pair updates per epoch, along with a predictor, computed at fit time, of when this budget suffices to keep stress close to that of a full sweep. Spending the budget on all pairs within randomly drawn blocks of points, rather than on uniformly sampled pairs, makes better use of the cache and reaches the same stress in substantially less time. Both methods are released as open-source, scikit-learn-compatible implementations.

\end{abstract}

\section{Introduction}

High-dimensional data arise whenever objects are described by more than a handful of features. \textit{Dimensionality reduction} (DR) makes such data visible by projecting it into two or three dimensions, and has become a standard first step in exploratory analysis. Among the most studied DR techniques is \textit{Multidimensional Scaling} (MDS)~\cite{borg2005modern}, which places points so that their low-dimensional distances match the high-dimensional ones as closely as possible, as measured by \emph{stress}.

Despite its popularity, standard MDS implementations, including the one in scikit-learn, still minimize stress using SMACOF~\cite{deleeuw1977,de2009multidimensional}, a full-batch majorization algorithm. Every iteration operates on the full $N \times N$ dissimilarity matrix, so both its time and its memory are quadratic in the number of points; SMACOF typically needs hundreds of such iterations and is sensitive to its initialization~\cite{borg2005modern}.

\begin{figure}[t]
    \centering
    \includegraphics[width=\linewidth]{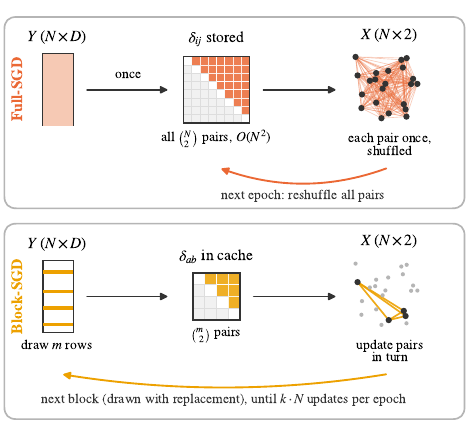}
    \caption{The two schemes of \sgdmds. \fullsgd computes all $\binom{N}{2}$ dissimilarities once and stores them; every epoch updates each pair exactly once, sampling without replacement. \blocksgd instead draws a block of $m$ points with replacement, computes the $\binom{m}{2}$ dissimilarities among their rows of $Y$ while these are in cache, and updates the block's pairs in turn.}
    \label{fig:concept}
    \vspace{-0.5cm}
\end{figure}

Stochastic gradient descent (SGD) offers a natural alternative: stress is a sum of pairwise terms, so it can be minimized one pair at a time. Graph drawing, which has long used MDS as a layout algorithm, has shown that this converges in far fewer passes than SMACOF and reaches better minima~\cite{zheng2018graph,borsig2020stochastic}. Yet no widely used MDS implementation for DR takes advantage of it. Faster alternatives in the DR literature instead relax the objective: Landmark~\cite{desilva2004landmark} and Pivot MDS~\cite{brandes2007pivot} optimize the strain of classical MDS, while the stochastic SQuaD-MDS~\cite{lambert2022squadmds} optimizes a scale-free per-quartet stress proxy. Enhanced Force-Scheme~\cite{ros2026force} arrives independently at essentially the stochastic scheme of graph drawing, but still visits all pairs in every iteration.

In this work, we show that SGD works well for stress minimization in metric MDS of vector data and also show how best to scale it without giving up too much quality. We first adapt the SGD solver of Zheng et al.~\cite{zheng2018graph}, which matches or improves on SMACOF's embedding quality while running substantially faster. Since a full sweep over all pairs remains quadratic, we then fix a budget of $k \cdot N$ pair updates per epoch, and show that a single eigenvalue ratio, computed at runtime, predicts when this budget keeps stress close to that of a full sweep. Finally, spending the budget on all pairs within randomly drawn blocks of points (\autoref{fig:concept}), rather than on independent pairs, makes far better use of the cache: it reaches the same stress in a quarter to half the time, and embeds $50{,}000$ points in $1$--$2\%$ of the time of \fullsgd.

Our contributions are:
\begin{itemize}
    \item \textbf{\sgdmds:} an SGD optimization scheme for metric MDS of vector data, which matches or improves on the embedding quality of scikit-learn's SMACOF while running substantially faster.
    \item \textbf{Scaling \sgdmds:} a linear-time-per-epoch scheme that performs a fixed budget of pair updates per epoch, together with a predictor, computed at fit time, of when this budget suffices.
    \item \textbf{Evaluation:} a comparison with SMACOF, Enhanced Force-Scheme, SQuaD-MDS and Pivot MDS on 17 benchmark datasets and eight large sources of up to $50{,}000$ points. On the benchmark, \fullsgd reaches a median of $6.3\%$ lower stress than SMACOF in under half its runtime, and \blocksgd at $k = 200$ is still $0.9\%$ lower in a sixth of the runtime. On the large sources, \blocksgd comes within $2\%$ of the best embedding found in about $20$\,s and with memory little beyond the input, where \fullsgd needs over an hour and $122$\,GB at $50{,}000$ points. 
\end{itemize}
We provide an open-source, scikit-learn-compatible implementation providing all variants, together with all data and experiments, at {\url{https://github.com/DanielHangan01/scikit-learn}}. A preliminary version of this article appeared in the GDxDR workshop~\cite{hangan2026}.

\section{Background and Related Work}
\label{sec:related}

Given a high-dimensional point set $Y \in \mathbb{R}^{N \times D}$ of $N$ points in $D$ dimensional space, dimensionality reduction (DR) seeks a ``faithful'' representation $X$ in two or three dimensions, for visualization. No such map can preserve every relationship at once, so each method must decide which properties matter.

\subsection{Local and Global Dimensionality Reduction}

A defining split is whether to prioritize \textit{local} or \textit{global} relations~\cite{espadoto2019toward}. Neighbor embeddings such as t-SNE~\cite{van2008visualizing} and UMAP~\cite{mcinnes2018umap} keep points that are close in high dimensions close in the embedding, while all other pairs enter only through a generic repulsion that keeps them apart, regardless of how far apart they are. Global methods such as PCA and MDS~\cite{borg2005modern} instead preserve the overall geometry, MDS directly in terms of pairwise distances.

Neighbor embeddings reliably reveal clusters, but because distances between non-neighbors are not preserved, the relative placement, spacing and size of those clusters carry little meaning. Analysts nonetheless read such relations off DR plots, leading to incorrect conclusions~\cite{jeon2025stop}. The neighbor-embedding literature has responded with methods that restore some global structure, such as TriMap~\cite{amid2019trimap}, PaCMAP~\cite{wang2021pacmap}, UMATO~\cite{jeon2022umato} and SQuaD-MDS~\cite{lambert2022squadmds}, each trading some global fidelity for local structure. Where distances themselves matter, MDS remains the direct choice: it embeds any dissimilarity, and its objective, stress, is also the standard measure of global embedding quality.

\subsection{Multidimensional Scaling}
\label{sec:mds}

MDS comes in three main variants. Classical scaling~\cite{torgerson1952multidimensional} assumes the dissimilarities are Euclidean and recovers coordinates in closed form by eigendecomposition of the double-centered dissimilarity matrix; it is fast and deterministic, but optimizes an inner-product objective called \textit{strain} and degrades when the dissimilarities are not truly Euclidean~\cite{espadoto2019toward}. Non-metric MDS~\cite{shepard1962analysis,kruskal1964multidimensional} preserves only the rank order of the dissimilarities. We use MDS as shorthand for \emph{metric} MDS, which matches input distances to embedded distances directly by minimizing the stress
\begin{equation}
    \label{eq:stress}
    \sigma(X) = \sum_{i<j} w_{ij} \left( \delta_{ij} - d_{ij} \right)^2,
\end{equation}
where $\delta_{ij}$ are the input dissimilarities, $d_{ij} = \lVert x_i - x_j \rVert$ the Euclidean distances between the points $x_i$ of the embedding $X$, and $w_{ij}$ weights. Except where noted, we use uniform weights $w_{ij}=1$, as is standard in DR~\cite{buja2008data}.

Stress is also among the most common measures of global projection quality: Kruskal introduced it as a goodness-of-fit measure~\cite{kruskal1964multidimensional}, and it remains standard in DR surveys and benchmarks~\cite{espadoto2019toward,nonato2019multidimensional}. Because raw stress depends on the scale (size) of the embedding, we measure scale-normalized stress for evaluation~\cite{sns_snkl}.

Stress is well-defined for any dissimilarities. Graph drawing (GD) applies it to shortest-path distances under the name \emph{stress model}, typically with $w_{ij} = \delta_{ij}^{-2}$~\cite{kamada1989algorithm,gansner2004graph}, where low stress is likewise a standard quality criterion~\cite{di2024evaluating,mooney2024perception}; Paulovich et al.~\cite{paulovich2024} make the connection to DR explicit. Despite the shared objective, the communities have settled on different optimizers: DR has continued to rely on SMACOF, whereas GD has turned to stochastic methods~\cite{zheng2018graph}.

\subsection{SMACOF}
\label{sec:smacof}

SMACOF~\cite{deleeuw1977,de2009multidimensional,borg2005modern} (\emph{Scaling by MAjorizing a COmplicated Function}) is a majorization--minimization algorithm: rather than minimizing the non-convex stress directly, each iteration minimizes a convex surrogate that equals $\sigma$ at the current configuration and is never below it. The surrogate follows from expanding the stress (\autoref{eq:stress}) into three terms,
\begin{equation}
    \sigma(X) = \sum_{i<j} w_{ij}\delta_{ij}^2 + \sum_{i<j} w_{ij} d_{ij}^2 - 2\sum_{i<j} w_{ij}\delta_{ij}d_{ij},
\end{equation}
where the first term is constant and the second is quadratic in $X$. Only the third is problematic. Bounding each $d_{ij}$ from below via the Cauchy--Schwarz inequality bounds this term from above, and yields a convex quadratic majorizer of $\sigma$~\cite{borg2005modern}. Its minimizer has a closed form, the Guttman transform, and iterating it produces a monotonically non-increasing sequence of stress values that converges to a stationary point~\cite{deleeuw1977}.

Each update is global and synchronous: the Guttman transform aggregates all $\binom{N}{2}$ pairs before any point moves, so an iteration costs $O(N^2)$ time and is deterministic given the initialization, to which the result is sensitive~\cite{borg2005modern}. Typical implementations, including scikit-learn's, also hold the full dissimilarity matrix, so memory is quadratic as well; with hundreds of iterations typically needed, exact SMACOF becomes impractical beyond a few thousand points.

\subsection{Stochastic Optimization for MDS}
\label{sec:stochastic-mds}

The approach we build on comes from graph drawing. Zheng et al.~\cite{zheng2018graph} minimize stress by stochastic gradient descent (SGD): each step takes one pair $(i,j)$ and moves its two points along the line joining them, so that their distance moves part of the way toward $\delta_{ij}$; each move is capped so that the pair is not pushed past that target, and the order of pairs is shuffled every epoch. Because the configuration changes after every pair rather than after a full pass, information propagates within a single epoch, this results in faster convergence than stress majorization with fewer poor local minima. The method is available in Graphviz, and has been replicated~\cite{borsig2020stochastic} and extended~\cite{giovannangeli2022forbid,ahmed2022multicriteria}.

In DR, stochastic optimization of MDS-like objectives is less common. Rajawat and Kumar~\cite{rajawat2017} proposed a stochastic variant of SMACOF for online MDS in sensor networks, a setting in which data arrive over time, rather than for static visualization. The Force Scheme~\cite{tejada2003improved} takes each point in turn and immediately moves every other point towards or away from it in proportion to the difference between their projected and original distances. 
{ Ros et al.~\cite{ros2026force} 
propose Enhanced Force-Scheme (EFS), which visits pairs in random order with a decaying learning rate and moves both points of a pair by a fraction of $\delta_{ij} - d_{ij}$ along the line joining them. They do not regard EFS as a stress solver: comparing it with metric MDS, they find the two ``\emph{closely matched in both metrics [stress and correlation] \ldots\ despite mMDS specifically optimizing for stress, whereas EFS does not}''~\cite{ros2026force}. As implemented, however, its update coincides with the SGD step on stress of Zheng et al., which EFS arrives at.}

SQuaD-MDS~\cite{lambert2022squadmds} optimizes a different objective. In each iteration, it splits the points into $N/4$ random quartets and takes a gradient step on a stress defined on the six distances within each quartet, each divided by the quartet's total distance, so that an iteration costs $O(N)$. This normalization makes its objective invariant to the scale of the embedding, and the method is proposed both as a lightweight MDS and as a global term to combine with neighbor embeddings. Its quartets inspired \blocksgd (\autoref{sec:budget}), which likewise updates all pairs within a small random group of points at a time, but minimizes stress itself rather than a normalized proxy, and uses groups of 16 points rather than four, so that each data row read from memory serves more updates.

\subsection{Approximation Schemes}
\label{sec:approx}
Scalable alternatives to full MDS fall into two families. Spectral methods approximate classical MDS: Landmark MDS~\cite{desilva2004landmark} embeds $k$ landmarks by classical MDS and places every other point by triangulation from its distances to them, and Pivot MDS~\cite{brandes2007pivot} recovers all coordinates from the leading singular vectors of the double-centred $N \times k$ matrix of distances to $k$ pivots. Both need only $O(k \cdot N)$ distances, but optimize strain rather than stress. Sampling methods instead minimize a stress-like energy over a subset of pairs. Chalmers' spring model~\cite{chalmers1996linear} updates each point against a small set of neighbours; Morrison et al.~\cite{morrison2003fast} apply it to a sample of $\sqrt{N}$ points and interpolate the rest, and Glimmer~\cite{ingram2009glimmer} combines it with a multilevel scheme on the GPU. In graph drawing, the sparse stress model~\cite{ortmann2017sparse} keeps the graph's edges and the pairs between vertices and a set of pivots, each pivot term weighted to stand for the vertices of its region. Our proposed approximation scheme falls into this second family, though its samples occur in blocks and do not rely on graph edges. Of all the methods we compare against, each is either slower than \blocksgd or reaches higher stress, and most are both (Sections~\ref{sec:eval-smacof} and~\ref{sec:eval-scale}).

\section{Multidimensional Scaling by Stochastic Gradient Descent}
\label{sec:method}

We propose \sgdmds, stochastic stress minimization for metric MDS of vector data, in two variants. \begin{compactenum}
 \item \emph{\fullsgd} adapts the SGD stress solver of Zheng et al.~\cite{zheng2018graph} from graph inputs to high dimensional data: each epoch visits every pair once in random order, moves both points immediately, and caps each move at the pair's target distance. It outperforms SMACOF in both running time and quality as measured by stress, but each epoch remains quadratic in $N$.
 \item \emph{\blocksgd} replaces the sweep by a stochastic estimate: each epoch spends a budget of $k \cdot N$ updates on all pairs within small random blocks of points, making it linear in $N$ and letting each costly row read serve many updates. The budget per point, $k$, trades stress for runtime, and whether a given budget suffices can be predicted from the data before fitting. At a moderate budget, \blocksgd still improves on SMACOF's stress in a fraction of its runtime, and on most data comes close to the stress of \fullsgd at sizes where the full sweep is no longer practical.
\end{compactenum}

We first describe \fullsgd and its adaptation to vector data, then \blocksgd, its comparison with pivot-based sampling, and a predictor of when its budget suffices. Both are implemented in one estimator, \texttt{SGDMDS}, which follows the interface of \texttt{scikit-learn}'s \texttt{MDS}; its inner loops are compiled with Cython.

\begin{figure*}[t]
    \centering
    \includegraphics[width=0.8\linewidth]{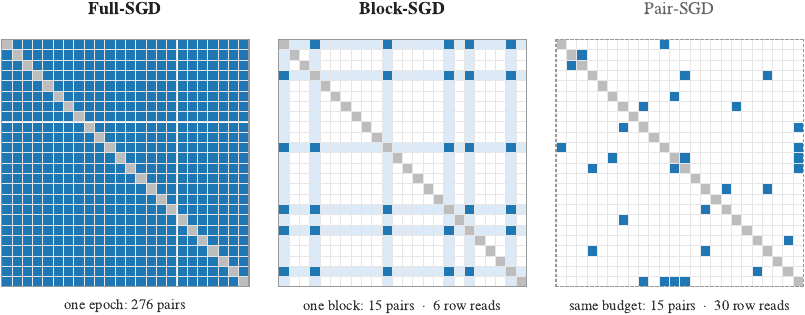}
    \caption{The pairs each scheme updates, shown in the pair matrix of a toy dataset ($N = 24$); shaded cells are updated pairs. \fullsgd updates all $\binom{N}{2}$ pairs in every epoch. One step of \blocksgd draws $m$ random points (here $m = 6$; their rows and columns tinted) and updates the $\binom{m}{2}$ pairs among them, so that 15 updates read only 6 rows from memory; an epoch repeats such steps until its budget of $k \cdot N$ updates is spent. The ablation \pairsgd spends the same 15 updates on independently drawn pairs, which read 30 rows.}
    \label{fig:sampling}
\end{figure*}

\subsection{Full-SGD}
\label{sec:solver}

\begin{algorithm}[t]
\caption{\sgdmds with its two modes: a full sweep over all pairs, and stochastic estimation with a budget of $kN$ pair updates per epoch, spent on blocks of $m$ points. Defaults: $T = 30$, $\eta_0 = 0.5$, $m = 16$.}
\label{alg:sgdmds}
\small
\begin{algorithmic}[1]
\Require data $y_1,\dots,y_N \in \mathbb{R}^D$; epochs $T$; initial rate $\eta_0$; mode $\in \{$\textsc{full}, \textsc{stochastic}$\}$; budget $k$; block size $m$
\Procedure{Update}{$i, j, \delta, \eta$} \Comment{one SGD step on pair $(i,j)$}
  \If{$i = j$} \Return \EndIf
  \State $d \gets \lVert x_i - x_j \rVert$
  \State $\mu \gets \min(w_{ij}\,\eta,\, 1)$ 
  \State $g \gets \mu\,\frac{d - \delta}{2d}\,(x_i - x_j)$ \Comment{Capped gradient}
  \State $x_i \gets x_i - g$; \quad $x_j \gets x_j + g$
\EndProcedure
\State $x_i \sim \mathcal{N}(0, I_t)$ for all $i$
\If{mode $=$ \textsc{full}} \State $\delta_{ij} \gets \lVert y_i - y_j \rVert$ for all $i<j$ \Comment{$O(N^2)$ memory} \EndIf
\For{$t = 0, \dots, T-1$}
  \State $\eta \gets \eta(t)$ 
  \If{mode $=$ \textsc{full}}
    \For{$(i,j)$ in a random permutation of all pairs $i<j$}
      \State \Call{Update}{$i, j, \delta_{ij}, \eta$}
    \EndFor
  \Else \Comment{\textsc{blocked}}
    \State $c \gets 0$
    \While{$c < kN$}
      \State draw $s_1, \dots, s_m$ uniformly from $\{1,\dots,N\}$
      \State $P \gets$ first $\min\bigl(\binom{m}{2},\, kN - c\bigr)$ pairs $(a,b)$, $a<b$
      \State $\delta_{ab} \gets \lVert y_{s_a} - y_{s_b} \rVert$ for $(a,b) \in P$ \Comment{rows $y_{s_\cdot}$ stay in cache}
      \For{$(a,b) \in P$} \State \Call{Update}{$s_a, s_b, \delta_{ab}, \eta$} \EndFor
      \State $c \gets c + \lvert P \rvert$
    \EndWhile
  \EndIf
\EndFor
\State \Return $X$
\end{algorithmic}
\end{algorithm}

Each term of the stress function (\autoref{eq:stress}) corresponds to a single pair $(i,j)$. Rather than evaluating the full objective, we sample one pair, compute the gradient of its local contribution, and update the embedding immediately. The update for $x_i$ with learning rate $\eta(t)$ (absorbing constants) is
\begin{equation}
    x_i \leftarrow x_i - \eta(t)\, w_{ij}\left(d_{ij} - \delta_{ij}\right)\frac{(x_i - x_j)}{d_{ij}},
    \label{eq:update}
\end{equation}
with $x_j$ updated symmetrically in the opposite direction. The factor $(d_{ij} - \delta_{ij})$ is the signed violation of the metric constraint, so the pair is pulled together or pushed apart in proportion to its error. This is the partial gradient with respect to $x_i$ of stress; Algorithm \autoref{alg:sgdmds} gives the exact update together with \fullsgd.

The substantive difference from the graph setting is the source of $\delta_{ij}$. In graph layout, dissimilarities are shortest-path distances, which require an all-pairs shortest-path computation and must therefore be precomputed. In DR, they are distances between feature vectors: each depends only on its two rows and costs $O(D)$, so it can be computed on demand when its pair is updated. We therefore provide two execution modes.

\paragraph{Precomputed mode.} For smaller datasets (we recommend up to $N \approx 20{,}000$), we precompute the pairwise distances and prioritize throughput. Before each epoch the pairs are shuffled and iterated over, so an epoch is a full sweep over all $\binom{N}{2}$ pairs, sampled without replacement. Precomputation makes each update a table lookup, at the cost of the $O(N^2)$ storage.

\paragraph{Lazy mode.} For larger datasets, where an $N \times N$ matrix is infeasible, we bypass the pairs list entirely and sample indices $(i,j)$ with replacement, computing $\delta_{ij}$ from raw features on the fly. This achieves $O(1)$ auxiliary memory (only storing the input and output is needed) at the cost of recomputing each distance, and hence more time per epoch. This allows the full stress objective to be optimized past the scale at which matrix-based implementations become impractical, and this approach is not feasible in the graph setting. 

\paragraph{Learning rate.} The step size of epoch $t$ is set by a learning rate $\eta(t)$, which decays from an initial rate $\eta_0$ to a final rate $\varepsilon$. For the DR setting, we found the schedule of Zheng et al. required two modifications. First, we use a fixed initial rate rather than one derived from the weights; a grid search over a range of candidates selected $\eta_0 = 0.5$ as the best convergence speed on our benchmark. Second, their ``convergent schedule'' sets the transition from an exponential decay phase to a harmonic one ($\eta(t) \propto 1/t$) dynamically from the weight ratio $w_{\max}/w_{\min}$. Under the uniform weights standard in MDS this ratio is $1$ and the criterion degenerates, so we instead fix the transition at $50\%$ of the epoch budget: the rate decays exponentially from $\eta_0$ to $0.1\,\eta_0$ over the first $T/2$ epochs, and then harmonically to $\varepsilon = 10^{-3}$ at epoch $T$. This creates large steps early for global structure, harmonic decay thereafter for convergence. Each update moves the distance of a pair a fraction $\mu = \min(w_{ij}\,\eta, 1)$ of the way toward its target (Algorithm~\ref{alg:sgdmds}); the cap at $1$, from Zheng et al., keeps a step from overshooting the target. With uniform weights and $\eta_0 \leq 1$, $\mu = \eta$ stays below the cap, which therefore matters only for weighted stress.

\subsection{Block-SGD}
\label{sec:budget}

Computing dissimilarities on the fly removes the $O(N^2)$ memory cost, but \fullsgd still performs $\binom{N}{2}$ updates per epoch, and this limits the method to datasets with up to a few thousand points. Our second scheme therefore replaces the sweep by a stochastic estimate of the full stress, decoupling the number of updates from the number of pairs through an explicit \emph{update budget}
\begin{equation}
    \label{eq:budget}
    B = k \cdot N .
\end{equation}
The hyperparameter $k$ has a simple interpretation: each point can participate in approximately $2k$ updates per epoch, independently of dataset size.

\paragraph{Pair-SGD.} We first tried a straightforward approximation. In its simplest form, each epoch draws $B$ pairs by choosing $i$ and $j$ uniformly and independently from all $N$ points, with replacement.
Notably, this is not likely to touch all pairs even as $B$ grows. Choosing $B = \binom{N}{2}$ it would visit only ${\approx}1 - e^{-1}$ of the distinct pairs while revisiting others. Each draw is nonetheless an unbiased sample of the full stress gradient.

An epoch performs $O(k \cdot N)$ updates in place of $O(N^2)$, each requiring $O(D)$ operations to compute a distance from raw features, for $O(k \cdot N \cdot D)$ work in $O(N \cdot D)$ memory; both are linear in $N$. Relative to \fullsgd, the update count is reduced by a factor of
\begin{equation}
    \label{eq:reduction}
    \frac{\binom{N}{2}}{k \cdot N} = \frac{N-1}{2k} ,
\end{equation}
a ratio that itself grows with $N$, reaching $125\times$ at $k = 200$ and $N = 50{,}000$. Stochastic estimation therefore becomes more advantageous as $N$ increases, which accounts for the scaling behaviour reported in Section~\ref{sec:eval-scale}. It always computes distances on demand, since its purpose is to avoid the $O(N^2)$ matrix; on small, high-dimensional data this makes it slower than \fullsgd, whose updates are table lookups (\autoref{sec:cost}).

\paragraph{Arriving at Block-SGD.}
\label{sec:blocked}
\pairsgd is simple, but its speedup over \fullsgd falls well short of its reduction in updates: each update reads the feature rows of two independently drawn points from memory, uses them for a single distance, and discards them, and for high-dimensional data this memory traffic, rather than arithmetic, dominates the per-update cost. \blocksgd therefore spends the budget on blocks of points instead (Algorithm \autoref{alg:sgdmds} and \autoref{fig:sampling}). Each step draws a \emph{block} of $m$ points uniformly at random, with replacement, computes the dissimilarities of all $\binom{m}{2}$ pairs within it while its $m$ rows remain in cache, and then applies the pair updates of Equation~\ref{eq:update} sequentially, so that each update acts on the positions left by the previous one. Blocks are drawn until the epoch's budget of $B$ pair updates is spent, with the last block truncated; the budget is therefore counted in pairs rather than blocks, and \pairsgd is the special case $m = 2$. Since points are drawn with replacement, a block can contain the same point twice; such a pair is skipped but counted, which affects a fraction $1/N$ of the budget. Grouping points in this way was inspired by the quartets of SQuaD-MDS~\cite{lambert2022squadmds}, which in our formulation uses blocks of $m = 4$.

A block of $m$ rows yields $(m-1)/2$ distances per row read, against $1/2$ for \pairsgd; at $m = 16$, this yields a fifteen times reduction in row reads at the same budget. The price is that the pairs of a block are no longer independent: each pair is still uniformly distributed over all $\binom{N}{2}$ pairs, but pairs within a block share their points, so the variance argument above does not carry over exactly. This appears to cost little empirically: at equal $k$, blocks reach the same or slightly lower stress than \pairsgd in about half the time or less. Blocks of $m = 16$ are therefore our default.
We use $m = 16$, large enough to gain most of the speedup from reusing row reads, yet small enough that the updates within an epoch do not become strongly correlated.

\paragraph{Pivot-Restricted Sampling.}
\label{sec:pivot}
Given the landmark- and pivot-based methods of \autoref{sec:related}, an apparently more principled route to an $O(k \cdot N)$ epoch is to select pairs beforehand rather than sample them: choose $k$ pivots and update only the pairs between each point and the pivots. We tested this alternative before adopting uniform sampling, on six small datasets at $k = 50$ (details in the supplemental material). At an equal budget, it reaches a final stress $5$--$9\times$ that of \pairsgd, and neither selecting pivots in a PCA subspace nor retuning the learning rate closes the gap. Spending a share of the budget on pivot pairs and the rest on uniform pairs shows that the sampling distribution is at fault: a quarter of the budget on pivot pairs does no harm, but relying on them does. Pivot MDS succeeds at small $k$ because its spectral solve propagates the pivots' geometry to all other points. A stochastic solver has no such step: pairs that are never sampled are constraints that are never enforced, and pivot restriction leaves almost all pairs, those between non-pivot points, unconstrained. For a stochastic solver, coverage of the pair space matters more than the informativeness of individual pairs.

\subsection{Choosing the Budget}
\label{sec:strain}

\begin{figure}[t]
    \centering
    \includegraphics[width=\linewidth]{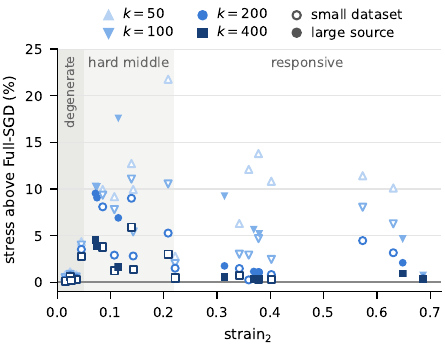}
    \caption{Median stress overhead of \blocksgd relative to \fullsgd against $\mathrm{strain}_2$ for each dataset in the benchmark (both small and large). Shading marks the degenerate and hard-middle regimes. Outside the degenerate regime, the less embeddable the data, the larger the budget needed.}
    \label{fig:budget}
    \vspace{-0.3cm}
\end{figure}

How large must $k$ be, and on which data? We report the \emph{stress overhead} $\sigma_{\text{stochastic}} / \sigma_{\text{Full-SGD}} - 1$ against \fullsgd for all datasets in our benchmark (small and large). \blocksgd is measured at $k \in \{50, 100, 200, 400\}$; see \autoref{fig:budget}. We see roughly three types of data: degenerate complex datasets where minimizing stress is not effective anyway, Responsive datasets which allow for low-stress embeddings for small $k$, and a Hard middle where large $k$ is needed to achieve good stress.

\paragraph*{The Budget Need Not Grow with $N$:}
At a fixed $k = 200$, \blocksgd's overhead on well-embeddable sources stays within $2\%$ at every size, with no observable trend in $N$; on the hard-middle sources it creeps up by $1$--$3$ points. The budget $k^{*}$ needed to come within $5\%$ of \fullsgd grows by at most one doubling: $k=400$ is sufficient for nearly all datasets in our benchmark. 

\paragraph*{A Diagnostic for Budget Sufficiency:}
On some data a small $k$ matches \fullsgd; on others the overhead stays several percent above it even at large budgets. Which case applies can be predicted before fitting via a heuristic. With $\lambda_1 \geq \lambda_2 \geq \dots$ the positive eigenvalues of the classical-MDS Gram matrix $B = -\tfrac{1}{2} J \Delta^{(2)} J$, where $\Delta^{(2)}$ holds the squared dissimilarities and $J = I - \tfrac{1}{N}\mathbf{1}\mathbf{1}^{\top}$, let
\begin{equation}
    \label{eq:strain}
    \mathrm{strain}_2 \;=\; \frac{\lambda_1 + \lambda_2}{\sum_{\lambda_i > 0} \lambda_i} ,
\end{equation}
the share of the distance geometry that two dimensions can represent, a distance-based analogue of the variance explained by two principal components. We compute it on an $800$-point subsample, at negligible cost. \autoref{fig:budget} illustrates that, on our benchmark, $\mathrm{strain}_2$ is a strong predictor as an estimate of the linear intrinsic dimensionality of the data.

\begin{figure*}[t]
    \centering
    \includegraphics[width=\linewidth]{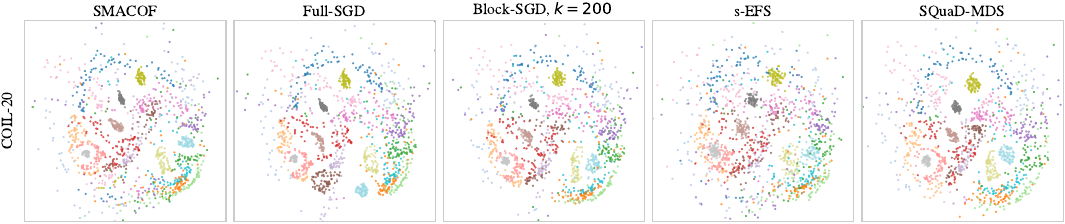}
    \caption{Embeddings of COIL-20 ($N = 1{,}440$; seed 42), coloured by object. Each embedding is centered, scaled and aligned to \fullsgd by rotation and reflection.}
    \label{fig:emb-main}
\end{figure*}

\paragraph*{Per-Update Cost:}
\phantomsection\label{sec:cost}
Fewer updates do not translate one-to-one into less time, because the two kinds of update differ in cost. A \fullsgd update looks up its dissimilarity in a precomputed matrix, whereas a stochastic update computes it from two rows of features, at a cost that grows with $D$. The speedup over \fullsgd is therefore the reduction in updates times the ratio of the per-update costs:
\begin{equation}
    \label{eq:speedup}
    \text{speedup} \;\approx\; \underbrace{\frac{N-1}{2k}}_{\text{grows with } N} \cdot \underbrace{\frac{c_{\text{full}}}{c_{\text{stoch}}(D)}}_{\text{depends on } D} .
\end{equation}
The first factor keeps growing with $N$, while the second levels off once the data outgrow the cache. Stochastic estimation therefore always overtakes \fullsgd as $N$ grows, and $D$ only decides from which size on. On high-dimensional data, a stochastic update costs more than a lookup, so on small datasets \fullsgd is the faster of the two. On low-dimensional data, it costs less, since at large $N$ \fullsgd's lookups go to a matrix of many gigabytes that does not fit in the cache; at $D \leq 8$, the measured speedup exceeds the reduction in updates (\autoref{eq:reduction}) by about $10\times$. The budget is thus set by the data, through $\mathrm{strain}_2$ (\autoref{eq:strain}), and the cost of each unit of budget by $D$; \autoref{sec:eval-scale} reports the resulting speedups.

\paragraph*{Recommendation:}
We recommend $k = 200$ (${\approx}1$--$2\%$ overhead on responsive data), with $k = 100$ as a practical minimum (${\approx}3$--$10\%$); smaller budgets vary widely across seeds at large $N$. On small, high-dimensional data ($N \lesssim 1{,}100$ with $D \geq 500$), each update's $O(D)$ distance costs more than the budget saves, and sampling is slower than \fullsgd. The budget and the epoch count should not both be reduced: halving the epochs from 30 to 15 leaves \fullsgd unchanged, but costs stochastic runs a penalty that grows with $\mathrm{strain}_2$.

\section{Evaluation}

After describing the setup (Section~\ref{sec:setup}), the evaluation comprises two parts. Section~\ref{sec:eval-smacof} compares the stochastic solver against SMACOF on a standard benchmark collection. Section~\ref{sec:eval-scale} evaluates stochastic estimation at problem sizes for which SMACOF is not feasible.

\subsection{Experimental Setup}
\label{sec:setup}

\paragraph*{Datasets:}
Our main benchmark is the collection of Espadoto et al.~\cite{espadoto2019toward}, of which we use 17 of its 18 datasets at their full size; we leave out ORL, due to a mistake in its preprocessing. At these sizes SMACOF runs on commodity hardware, so it serves as the baseline. For problem sizes at which SMACOF is no longer practical, we use the eight large sources of Table~\ref{tab:sources} (Section~\ref{sec:eval-scale}), each subsampled with a fixed seed to $N \in \{10{,}000, 20{,}000, 35{,}000, 50{,}000\}$ (California housing to $10{,}000$ and its full $20{,}640$), and, for runtime scaling, three synthetic manifolds (s-curve, swiss roll, torus) padded with Gaussian noise columns to $D = 100$, $300$ and $500$, at $N = 500$--$5{,}000$. Every dataset is standardized to zero mean and unit variance per feature before optimization.

\paragraph*{Methods and Settings:}
SMACOF is \texttt{scikit-learn}'s metric \texttt{MDS} at its default settings (at most 300 iterations and tolerance $10^{-6}$), from a random initialization.
Random is \texttt{scikit-learn}'s default initialization; we discuss SMACOF from a classical-MDS initialization at the end of \autoref{sec:eval-smacof}.
Both of our proposed schemes use the defaults of Algorithm~\ref{alg:sgdmds}: uniform weights, a standard-normal initialization, $T = 30$ epochs, and the hybrid schedule described. \blocksgd uses blocks of $m = 16$ points and $k = 200$ as its default. Baselines are SQuaD-MDS~\cite{lambert2022squadmds}, in our re-implementation at the best setting found by tuning (supplemental material), and Enhanced Force-Scheme~\cite{ros2026force} in full (EFS) and sampled (s-EFS) form with its published defaults. We also compare against Pivot MDS~\cite{brandes2007pivot}, a spectral method that optimizes strain, with MaxMin selection of 200 pivots (supplemental material).

\paragraph*{Seeds, Hardware and Timing:}
We run every method with 10 seeds on the small benchmark and 5 seeds on the larger data, except \fullsgd, which stores all pairs, with 3 seeds at $N = 10{,}000$ and 1 above. These experiments were run on two nodes with identical AMD EPYC 9555 CPUs, using Python~3.13, NumPy~2.3, and our \texttt{scikit-learn} fork (1.10.dev). Every run was single-threaded, with BLAS limited to one thread as well. EFS allows multi-threading, which produces identical embeddings; runtimes on 8-threads are found in supplemental material. Runtime is the wall-clock time from features to embedding; it includes computing input distances but not evaluating stress.

\paragraph*{Quality Measure:}
We score every embedding by its raw stress over all pairs (\autoref{eq:stress}), rescaling embeddings to their stress-optimal size~\cite{sns_snkl},
which makes SQuaD-MDS and the spectral methods comparable with the stress optimizers.

\begin{figure*}[t]
    \centering
    \includegraphics[width=\linewidth]{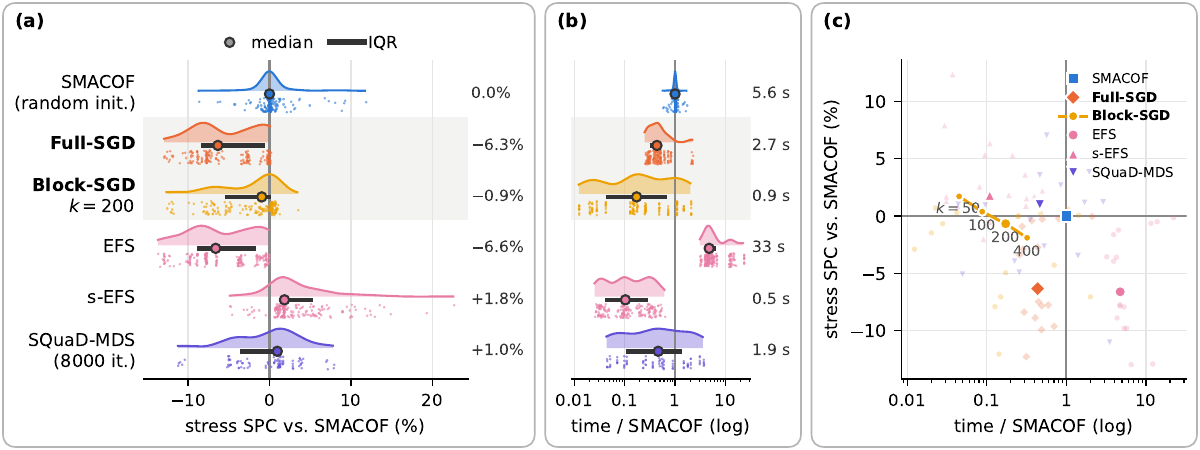}
    \caption{Performance on benchmark datasets, ten seeds each, against \texttt{scikit-learn}'s SMACOF from a random initialization. (a) SPC of stress (Equation~\ref{eq:spc}) for every run. (b) runtime relative to SMACOF for the same runs and rows; values on the right are median runtimes in seconds. (c) median SPC against median runtime relative to SMACOF (log scale), per dataset (faint) and across datasets (markers); \blocksgd is joined in order of $k$. Our two schemes (bold) are \fullsgd and \blocksgd, shown at $k = 200$ in (a) and (b).}
    \label{fig:spc-o}
\end{figure*}

\subsection{Small Datasets}
\label{sec:eval-smacof}

On the 17 benchmark datasets, SMACOF from a random initialization serves as the baseline, the default in the implementation, and is comparable to the other solvers. We summarize stress per run by the symmetric percent change against SMACOF,
\begin{equation}
    \label{eq:spc}
    \mathrm{SPC}_i = 100\% \cdot \frac{A_i - B_i}{\max(A_i, B_i)} ,
\end{equation}
where $A_i$ is the final stress of run $i$ and $B_i$ is the median SMACOF stress over the ten seeds on the same dataset; negative values indicate lower stress than SMACOF. We report medians over all runs of a method, and runtimes relative to SMACOF's median on the same dataset (Figure~\ref{fig:spc-o}).

\paragraph*{Full-SGD and EFS:}
\fullsgd reaches a median SPC of $-6.3\%$ in $0.44\times$ SMACOF's runtime. EFS reaches practically the same stress (median $-6.6\%$): it ends slightly lower, by a median of $0.3\%$ and by less than $1\%$ on 13 of the 17 datasets. This is expected from its running a median of 110 iterations against our 30 epochs: given a comparable 120 epochs, \fullsgd ends lower than EFS on 12 of the 17 datasets (supplemental material), so the advantage of EFS comes from its extra iterations rather than from its method. EFS is, however, much slower, taking $4.7\times$ SMACOF's runtime on one thread and $0.87\times$ on eight.

\paragraph*{Block-SGD and s-EFS:}
\blocksgd trades stress for runtime through its budget $k$. At $k = 50$ it is slightly worse than SMACOF ($+1.5\%$) in $0.04\times$ its runtime; from $k = 200$ on it is better ($-0.9\%$ in $0.17\times$, and $-1.9\%$ in $0.33\times$ at $k = 400$), and the gap to \fullsgd narrows with every doubling of $k$. Each doubling also doubles the runtime, so $k$ sets a predictable trade-off rather than a threshold, and $k = 200$ already improves on SMACOF at a sixth of its runtime. Blocks are what makes this budget cheap: \pairsgd, the ablation with the same budget but without blocks, reaches the same or slightly higher stress at equal $k$ but takes about twice as long ($0.37\times$ at $k = 200$, where it merely matches SMACOF), because every update reads two fresh feature rows instead of reusing the rows of its block. The sampled variant s-EFS takes a similar shortcut, updating about $N\sqrt{N}/2$ uniformly drawn pairs in each of a median of 40 iterations: it is fast ($0.10\times$) yet worse than SMACOF ($+1.8\%$), so that \blocksgd at $k = 100$ is both faster and better ($+0.4\%$ in $0.09\times$). 

\begin{figure*}[t]
    \centering
    \includegraphics[width=\linewidth]{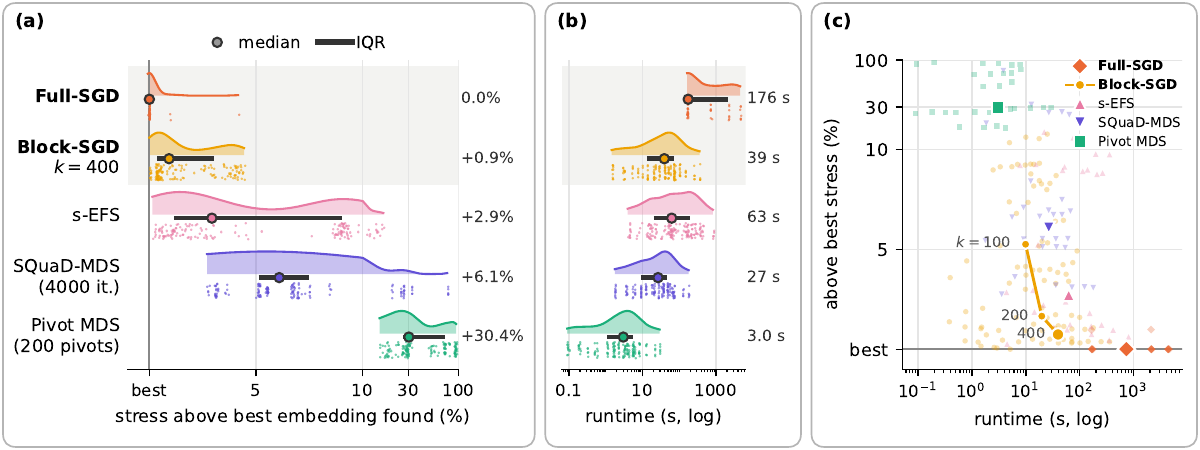}
    \caption{Stress and runtime at scale on the eight large sources ($N = 10{,}000$--$50{,}000$). SMACOF cannot be run at these sizes, so stress is shown as the percentage above the best embedding found by any method on the same source and size (``best''). Our schemes (bold) are \fullsgd and \blocksgd; SQuaD-MDS is shown at one setting for all sources and sizes, and Pivot MDS with 200 pivots. All runs use one thread. (a) stress per run, with \blocksgd at $k = 400$, on an axis that is linear up to $10\%$ and logarithmic above. (b) runtime per run in seconds (log scale), pooled over all sizes. (c) median stress against median runtime per source and size (faint) and across them (markers), with \blocksgd at $k = 100$, $200$ and $400$. Values on the right of the rainclouds are medians.}
    \label{fig:spc-p}
\end{figure*}

\paragraph*{SQuaD-MDS:}
For SQuaD-MDS we use the best setting found by tuning, one setting for all datasets (supplemental material). It reaches a median SPC of $+1.0\%$ in $0.46\times$ SMACOF's runtime, so it is both worse and slower than \blocksgd at $k = 200$ ($-0.9\%$ in $0.17\times$); with the authors' default setting it is faster ($0.06\times$) but far worse ($+23.9\%$).

\paragraph*{Pivot MDS:}
Pivot MDS takes a median of $0.1$\,s ($0.02\times$ SMACOF's runtime), but its stress is $1.3$--$12.6\times$ SMACOF's (median SPC $+70\%$). It is therefore left out of \autoref{fig:spc-o}; per-dataset values are in the supplemental material.

\paragraph*{SMACOF from a Classical Initialization:}
\phantomsection\label{sec:eval-classical}
\texttt{scikit-learn} plans to start SMACOF from classical MDS by default. On the 17 small datasets, this start lowers SMACOF's stress on every dataset, by a median of $5.6\%$ and by $10$--$14\%$ on Seismic, SVHN and HAR, and lets it converge in a median of 149 iterations, so that it runs in $0.76\times$ the time of random-init SMACOF. Its stress is then on par with \fullsgd's: \fullsgd ends lower on 7 of the 17 datasets and within $0.7\%$ in the median (Wilcoxon signed-rank, $p = 0.24$), and remains faster in the median ($0.80\times$). \blocksgd at $k = 200$ stays a median of $2.8\%$ above it, in $0.31\times$ its runtime. A classical start leaves SMACOF's quadratic time and memory unchanged, so it does not help at the sizes of \autoref{sec:eval-scale}. The supplemental material discusses this comparison in full, with per-dataset results.

\paragraph*{Embeddings:}
Differences of a few percent in stress are hard to see in the embeddings themselves. Figure~\ref{fig:emb-main} shows COIL-20, whose 20 objects form loops and clusters: all five methods arrange them alike, and \blocksgd reproduces \fullsgd's layout closely, while s-EFS draws the same structure with visibly more scatter. The supplemental material shows six further datasets.

\subsection{Large Datasets}
\label{sec:eval-scale}

On the eight large sources of \autoref{tab:sources}, subsampled to $N \in \{10{,}000, 20{,}000, 35{,}000, 50{,}000\}$ (California housing to $10{,}000$ and its full $20{,}640$), we do not run SMACOF. At these sizes a single instance takes 10s of minutes, even hours to run, and the scikit-learn implementation holds several dense $N\times N$ matrices in memory. For the same reasons we leave out EFS, which takes $1{,}639$\,s already at $N = 10{,}000$ ($253$\,s on eight threads). We therefore measure stress against the best embedding found: for each source and size, the lowest median stress reached by any method, which is \fullsgd on 28 of the 30 instances and \blocksgd and \pairsgd at $k = 400$ on one each. Runtimes are reported in seconds, on one thread (Figure~\ref{fig:spc-p}).

\begin{table}[t]
\centering
\caption{The eight large sources of the scale study, ordered by $\mathrm{strain}_2$. California housing is run at its true full size; the others are subsampled to a shared ladder.}
\label{tab:sources}
\small
\begin{tabular}{lrrr}
\toprule
source & $N$ avail. & $D$ & $\mathrm{strain}_2$ \\
\midrule
Feynman manifold (synthetic)   & 100,000 &     3 & 0.69 \\
California housing             &  20,640 &     8 & 0.65 \\
CIFAR-10 (raw pixels)          &  50,000 & 3,072 & 0.38 \\
Fashion-MNIST (raw pixels)     &  70,000 &   784 & 0.37 \\
PatchCamelyon (embeddings)     & 100,000 &   512 & 0.31 \\
MNIST digits (raw pixels)      &  70,000 &   784 & 0.12 \\
AG News (sentence embeddings)  & 100,000 &   384 & 0.08 \\
Tiny-ImageNet (embeddings)     & 100,000 &   512 & 0.07 \\
\bottomrule
\end{tabular}
\end{table}

\paragraph*{Full-SGD:}
\fullsgd defines the best embeddings, but at a high cost: it takes a median of $167$\,s at $N = 10{,}000$ and $4{,}362$\,s at $N = 50{,}000$, where its precomputed pairs alone occupy over 100\,GB of memory.

\paragraph*{Block-SGD and s-EFS:}
\blocksgd approaches the best embedding steadily with $k$, from a median of $+6.0\%$ above it at $k = 100$ to $+1.9\%$ at $k = 200$ and $+0.9\%$ at $k = 400$, in a median of $10$, $20$ and $39$\,s; at $N = 50{,}000$, it is $60$--$120\times$ faster than \fullsgd at $k = 400$ and $200$. How close \blocksgd comes to lowest stress depends on the data rather than on $N$: on responsive sources it settles within $1$--$2\%$ of \fullsgd at every size, whereas on the least embeddable sources (MNIST, AG News, Tiny-ImageNet) it stays a few percent above it, as predicted by $\mathrm{strain}_2$. Even there, the layouts agree: on MNIST at $N = 50{,}000$, \blocksgd at $k = 200$ arranges the digits as \fullsgd does in about $1/90$ of its runtime ($50$\,s against $4{,}583$\,s; embeddings in the supplemental material). The sampled variant s-EFS reaches $+2.9\%$ in $63$\,s ($12$\,s on eight threads), so that \blocksgd at $k = 200$ is both closer to the best and, on one thread, faster.

\paragraph*{SQuaD-MDS:}
SQuaD-MDS again uses a single setting for all sources and sizes (supplemental material). It does as much pair work as \blocksgd at $k = 200$ (one pass over $N/4$ quartets, $1.5\,N$ pairs, per iteration) and takes $27$\,s, but reaches $+6.1\%$, against $+1.9\%$ in $20$\,s; its worst cases are California housing ($+76\%$) and MNIST (up to $+32\%$).

\paragraph*{Pivot MDS:}
Pivot MDS is by far the fastest method, with a median of $3.0$\,s, but reaches $+30\%$ above the best embedding found ($+17\%$ to $+95\%$ across sources), against $+0.9\%$ for \blocksgd at $k = 400$, which takes about $13\times$ as long (supplemental material). Its speed does not come from a cheaper formulation: it performs the $O(k \cdot N \cdot D)$ distance work of one \blocksgd epoch once rather than in every epoch, and spends most of its time ($91\%$) selecting pivots. Nor does $\mathrm{strain}_2$ predict its gap: it comes closest to \fullsgd on AG News ($1.2\times$ its stress), among the least embeddable sources, and is furthest on California housing ($14\times$), among the most. Whether a sample of pair constraints determines the layout, which limits \blocksgd, is a different question from how far the strain optimum lies from the stress optimum, which limits Pivot MDS.

\paragraph*{Memory:}
Memory separates the methods more sharply than runtime. Methods that store distances for all pairs, SMACOF, \fullsgd and EFS, need memory quadratic in $N$: \fullsgd's precomputed distances and pair arrays reached a measured peak of $121.6$\,GB on AG News at $N = 50{,}000$. \blocksgd computes distances on demand and holds little beyond the input itself: the $N \times D$ data and the $N \times 2$ embedding, between $0.15$\,GB ($D = 384$) and $1.23$\,GB ($D = 3{,}072$), 100 to 800 times less than \fullsgd. s-EFS and SQuaD-MDS likewise compute distances on demand.

\subsection{Sensitivity to Initialization}
\label{sec:eval-seeds}

\begin{figure}[t]
    \centering
    \includegraphics[width=\linewidth]{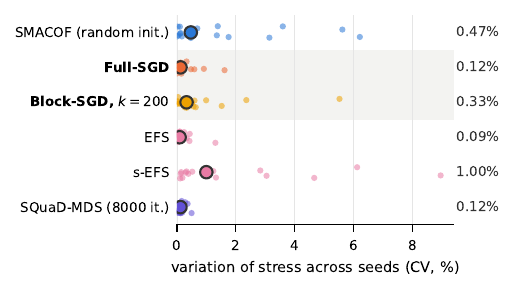}
    \caption{Variation of the final stress across seeds on the 17 small datasets: the coefficient of variation per dataset (dots), with the median over datasets (large marker and value on the right). 
    }
    \label{fig:seeds}
    \vspace{-0.3cm}
\end{figure}

SMACOF is a monotone descent method and is known to be sensitive to its initialization~\cite{borg2005modern}. To measure how much each method's result depends on its random seed, we compute, for every method and small dataset, the coefficient of variation of the final stress over the ten seeds (\autoref{fig:seeds}): for all runs over the same dataset, it is the standard deviation divided by the mean, expressed in percent. Dividing by the mean makes the spread comparable across datasets, whose stresses differ by orders of magnitude; a CV of $1\%$ means that a typical run's stress lies about $1\%$ from the method's average on that dataset. From the same random initialization, \fullsgd varies about four times less than SMACOF (median $0.12\%$ against $0.47\%$), and exceeds $1\%$ on one dataset against seven for SMACOF, whose worst case reaches $6.2\%$ (Seismic). \blocksgd varies more than \fullsgd (median $0.33\%$), as it samples its updates, but still less than SMACOF; its largest variation ($5.5\%$) occurs on the smallest dataset (Seismic, $N = 646$), where an epoch's budget of $k \cdot N$ updates is smallest in absolute terms. EFS behaves like \fullsgd ($0.09\%$) and s-EFS varies the most ($1.0\%$). The low variation of SQuaD-MDS ($0.12\%$) reflects its PCA initialization rather than its optimizer.

\section{Discussion, Limitations, and Conclusion}
\label{sec:conclusion}

\paragraph*{Discussion:}
Our results suggest that for metric MDS of vector data, the optimizer matters more than the objective's long-standing default solver would imply. Started from the same random initialization, \fullsgd reaches lower stress than SMACOF on the small datasets in less than half its runtime, and varies about four times less across seeds. We also make a  further observation that
SMACOF from a classical-MDS initialization closes most of its gap (\autoref{sec:eval-smacof}), which indicates that SMACOF's weakness lies in its sensitivity to the starting point rather than in its majorization update. Still, \fullsgd outperforms this strategy in quality, and both \sgdmds variants outperform in runtime.

The case for stochastic optimization becomes clear at scale. Every method that stores distances for all pairs, SMACOF, \fullsgd and EFS alike, needs time and memory quadratic in $N$; at $N = 50{,}000$, \fullsgd needs $122$\,GB and over an hour per fit. \blocksgd replaces the sweep by a fixed budget of updates per point, and its block structure keeps each update cheap: at $k = 200$ it reaches within $2\%$ of the best embedding found in about $20$\,s and with memory little beyond the input itself, while the alternatives either optimize a different objective and reach clearly higher stress (Pivot MDS, SQuaD-MDS) or reach higher stress in more time (s-EFS). Its budget does not need to grow with $N$, and $\mathrm{strain}_2$, computed at runtime, indicates in advance where a small budget will fall short. Where it does, these data are already poor candidates for distance-based projections, so this reflects the limits of the model more than those of the sampling scheme.

\paragraph*{Limitations:}
Our solvers are sequential, whereas EFS runs about six times faster on eight threads; on one thread, as in our protocol, \blocksgd is faster than s-EFS at lower stress, but on eight threads s-EFS overtakes it in runtime, though not in stress. \fullsgd's per-epoch reshuffle of all pairs becomes memory-bound as $N$ grows, so that on easily embedded synthetic data it falls behind SMACOF beyond a few thousand points. Like SGD in general, our solvers offer no monotonicity guarantee, and blocks correlate the updates within an epoch, so that the variance argument for \pairsgd holds only approximately. Our evaluation is limited to two-dimensional metric MDS with uniform weights and Euclidean input distances, to random initialization for our solvers, and to 17 small and 8 large datasets; the test of reduced epoch counts used \pairsgd rather than blocks. Embeddings in \autoref{fig:emb-main} and in the supplemental material show a single seed.

\paragraph*{Future Work:}
\blocksgd lends itself to parallelization: blocks that share no points can be updated concurrently, as EFS does for pairs, and with blocks of 16 points out of tens of thousands, conflicts between independently drawn blocks are rare enough for lock-free updates~\cite{niu2011hogwild}. A cache-friendly visiting order, relabelling points and visiting pairs in random blocks, would remove \fullsgd's memory-bound reshuffle. A PCA or classical initialization for our solvers, non-uniform weights, and an adaptive budget chosen from $\mathrm{strain}_2$ are natural extensions.

\paragraph*{Conclusion:}
Stochastic gradient descent works well for metric MDS of vector data and improves on SMACOF in quality, runtime, and consistency. Spending a fixed budget of updates per point on blocks of points extends it to sizes at which SMACOF and \fullsgd no longer fit in memory, at a small and predictable cost in stress. Both solvers are available as a \texttt{scikit-learn}-compatible estimator, and we hope that they make stress-based embeddings a practical default for large data, and that graph drawing and dimensionality reduction continue to learn from each other's optimizers.

\section*{Acknowledgments}
Experiments presented in this work were carried out using the CIT-TUM-HN cluster at TUM Campus Heilbronn.
Claude Opus 5.5 was used to assist in implementation and programming figure scripts. Grammarly was used to edit text for grammar and flow.

\bibliographystyle{eg-alpha-doi}
\bibliography{references}

\newpage 

\appendix

This document supplements the paper \emph{Multidimensional Scaling by Stochastic Gradient Descent}. Sections, figures, tables and equations numbered with the prefix S are in this document; numbers without it refer to the paper.

\section{Full Sweep at More Epochs}
\label{app:epochs}

To test whether the small stress advantage of EFS over \fullsgd reflects its larger iteration count, a median of 110 iterations against our 30 epochs, we re-ran \fullsgd with 30, 60, 120 and 200 epochs on all 17 small datasets, with ten seeds each and all other settings at their defaults (the learning-rate schedule stretches with the epoch count). \autoref{tab:epochs} compares EFS against each. At 30 epochs EFS ends significantly lower (two-sided Mann--Whitney $U$ test over the ten seeds, $p < 0.05$) on 12 of the 17 datasets, and at 60 epochs on five. At 120 epochs, close to its own iteration count, it does so only on IMDB, by $0.06\%$, while \fullsgd ends lower on nine; at 200 epochs \fullsgd ends lower on ten and EFS on none. Even at 120 epochs, \fullsgd takes a median of $0.27\times$ the runtime of EFS.

\begin{table}[h]
\centering
\caption{Median stress of EFS relative to \fullsgd at 30 to 200 epochs (negative: EFS lower).}
\label{tab:epochs}
\footnotesize
\setlength{\tabcolsep}{4pt}
\begin{tabular}{lrrrrr}
\toprule
 & & \multicolumn{4}{c}{\fullsgd epochs} \\
\cmidrule(lr){3-6}
dataset & $N$ & 30 & 60 & 120 & 200 \\
\midrule
Seismic & 646 & $-0.78\%$ & $-0.48\%$ & $-0.20\%$ & $-0.20\%$ \\
SVHN & 732 & $-3.32\%$ & $-1.79\%$ & $-1.01\%$ & $-0.17\%$ \\
HAR & 735 & $-1.54\%$ & $-0.45\%$ & $-0.21\%$ & $+0.10\%$ \\
SMS & 835 & $-0.29\%$ & $-0.10\%$ & $+0.16\%$ & $+0.27\%$ \\
FMD & 997 & $-0.32\%$ & $-0.25\%$ & $+0.56\%$ & $+0.76\%$ \\
CNAE-9 & 1{,}080 & $-0.37\%$ & $-0.06\%$ & $+0.25\%$ & $+0.56\%$ \\
COIL-20 & 1{,}440 & $-0.29\%$ & $-0.06\%$ & $+0.02\%$ & $+0.04\%$ \\
SECOM & 1{,}567 & $-0.73\%$ & $0.00\%$ & $+0.41\%$ & $+0.52\%$ \\
Bank & 2{,}059 & $-0.16\%$ & $+0.02\%$ & $+0.16\%$ & $+0.11\%$ \\
Sentiment & 2{,}748 & $-1.23\%$ & $-0.73\%$ & $-0.03\%$ & $+0.43\%$ \\
Fashion-MNIST & 3{,}000 & $-0.02\%$ & $+0.01\%$ & $+0.02\%$ & $+0.03\%$ \\
HIVA & 3{,}076 & $-0.28\%$ & $-0.03\%$ & $+0.06\%$ & $+0.08\%$ \\
Hatespeech & 3{,}221 & $-1.24\%$ & $-0.19\%$ & $+0.38\%$ & $+0.54\%$ \\
CIFAR-10 & 3{,}250 & $-0.03\%$ & $+0.01\%$ & $0.00\%$ & $+0.01\%$ \\
IMDB & 3{,}250 & $-0.12\%$ & $-0.09\%$ & $-0.06\%$ & $0.00\%$ \\
Spambase & 4{,}601 & $-0.19\%$ & $-0.04\%$ & $+0.16\%$ & $+0.18\%$ \\
Epileptic & 5{,}750 & $-0.19\%$ & $+0.01\%$ & $+0.21\%$ & $+0.20\%$ \\
\bottomrule
\end{tabular}
\end{table}

\section{Per-Dataset Results}
\label{app:sns}

Tables~\ref{tab:sns}--\ref{tab:runtime} list, for every method and dataset, the median scale-normalized stress~\cite{sns_snkl} (the stress at its optimal global scale divided by $\sum_{i<j} \delta_{ij}^2$), the median symmetric percent change of stress against the reference of the corresponding figure, and the median runtime. The large sources are shown at their largest size.

\begin{table*}[t]
\centering
\caption{Scale-normalized stress~\cite{sns_snkl} per dataset (lower is better). Medians over ten seeds on the small datasets and five on the large sources (one for the full sweep, three at $N = 10{,}000$); the large sources are shown at their largest size. Bold: best in the row at the printed precision. DNF: not run at this size (SMACOF on the large sources; full EFS was only run at $N = 10{,}000$). ---: not applicable, since a budget of $k \cdot N$ updates exceeds the number of pairs for $N < 2k + 1$. SQuaD-MDS uses the single setting of each study, and Pivot MDS uses MaxMin selection with 200 pivots. EFS and s-EFS run on one thread.}
\label{tab:sns}
\small
\begin{tabular}{lrrrrrrrrr}
\toprule
dataset & $N$ & SMACOF & Full-SGD & Block $k{=}200$ & Block $k{=}400$ & EFS & s-EFS & SQuaD & Pivot \\
\midrule
\multicolumn{10}{l}{\emph{Small datasets}} \\
Seismic & 646 & 0.0527 & 0.0462 & 0.0463 & --- & \textbf{0.0459} & 0.0556 & 0.0567 & 0.1971 \\
SVHN & 732 & 0.0388 & 0.0350 & 0.0361 & --- & \textbf{0.0338} & 0.0397 & 0.0345 & 0.0617 \\
HAR & 735 & 0.0459 & 0.0421 & 0.0440 & --- & \textbf{0.0414} & 0.0485 & 0.0443 & 0.0823 \\
SMS & 835 & 0.1199 & 0.1197 & 0.1200 & 0.1199 & \textbf{0.1193} & 0.1220 & 0.1214 & 0.6855 \\
FMD & 997 & 0.1110 & 0.1100 & 0.1116 & 0.1105 & \textbf{0.1096} & 0.1151 & 0.1123 & 0.1731 \\
CNAE-9 & 1{,}080 & 0.0732 & 0.0730 & 0.0733 & 0.0732 & \textbf{0.0727} & 0.0743 & 0.0761 & 0.9210 \\
COIL-20 & 1{,}440 & 0.0917 & 0.0859 & 0.0872 & 0.0865 & \textbf{0.0856} & 0.0941 & 0.0914 & 0.1212 \\
SECOM & 1{,}567 & 0.0993 & 0.0964 & 0.0992 & 0.0976 & \textbf{0.0957} & 0.1060 & 0.1030 & 0.7388 \\
Bank & 2{,}059 & 0.1106 & 0.1069 & 0.1099 & 0.1083 & \textbf{0.1067} & 0.1262 & 0.1117 & 0.3663 \\
Sentiment & 2{,}748 & 0.1262 & 0.1257 & 0.1266 & 0.1264 & \textbf{0.1241} & 0.1272 & 0.1282 & 0.6690 \\
Fashion-MNIST & 3{,}000 & 0.0721 & \textbf{0.0657} & 0.0664 & 0.0659 & \textbf{0.0657} & 0.0706 & 0.0692 & 0.1094 \\
HIVA & 3{,}076 & 0.1204 & 0.1114 & 0.1204 & 0.1156 & \textbf{0.1111} & 0.1226 & 0.1173 & 0.3682 \\
Hatespeech & 3{,}221 & 0.1233 & 0.1199 & 0.1241 & 0.1233 & \textbf{0.1184} & 0.1254 & 0.1239 & 0.4534 \\
IMDB & 3{,}250 & 0.1624 & 0.1623 & 0.1627 & 0.1625 & \textbf{0.1621} & 0.1638 & 0.1669 & 0.2527 \\
CIFAR-10 & 3{,}250 & 0.0782 & \textbf{0.0721} & 0.0727 & 0.0723 & \textbf{0.0721} & 0.0778 & 0.0744 & 0.1055 \\
Spambase & 4{,}601 & 0.0610 & 0.0562 & 0.0592 & 0.0579 & \textbf{0.0561} & 0.0662 & 0.0616 & 0.4335 \\
Epileptic & 5{,}750 & 0.0381 & 0.0344 & 0.0375 & 0.0364 & \textbf{0.0343} & 0.0385 & 0.0361 & 0.2772 \\
\midrule
\multicolumn{10}{l}{\emph{Large sources}} \\
California housing & 20{,}640 & DNF & \textbf{0.0260} & 0.0266 & 0.0263 & DNF & 0.0265 & 0.1092 & 0.4701 \\
AG News & 50{,}000 & DNF & \textbf{0.1597} & 0.1742 & 0.1659 & DNF & 0.1750 & 0.1712 & 0.1933 \\
CIFAR-10 (raw) & 50{,}000 & DNF & \textbf{0.0781} & 0.0789 & 0.0784 & DNF & 0.0786 & 0.0806 & 0.1106 \\
Fashion-MNIST & 50{,}000 & DNF & \textbf{0.0654} & 0.0662 & 0.0656 & DNF & 0.0657 & 0.0703 & 0.3065 \\
Feynman manifold & 50{,}000 & DNF & \textbf{0.0562} & 0.0564 & 0.0564 & DNF & 0.0567 & 0.0605 & 0.0761 \\
MNIST digits & 50{,}000 & DNF & \textbf{0.0803} & 0.0859 & 0.0816 & DNF & 0.0890 & 0.1065 & 0.7201 \\
PatchCamelyon & 50{,}000 & DNF & \textbf{0.0835} & 0.0849 & 0.0839 & DNF & 0.0845 & 0.0879 & 0.2939 \\
Tiny-ImageNet & 50{,}000 & DNF & \textbf{0.1493} & 0.1635 & 0.1560 & DNF & 0.1637 & 0.1580 & 0.2089 \\
\bottomrule
\end{tabular}
\end{table*}

\begin{table*}[t]
\centering
\caption{Symmetric percent change of stress (Equation~\ref{eq:spc}, in \%; lower is better), against SMACOF's median on the small datasets and against the best embedding found by any method on the large sources, as in Figures~\ref{fig:spc-o} and~\ref{fig:spc-p}. Medians over ten seeds on the small datasets and five on the large sources (one for the full sweep, three at $N = 10{,}000$); the large sources are shown at their largest size. Bold: best in the row at the printed precision. DNF: not run at this size (SMACOF on the large sources; full EFS was only run at $N = 10{,}000$). ---: not applicable, since a budget of $k \cdot N$ updates exceeds the number of pairs for $N < 2k + 1$. SQuaD-MDS uses the single setting of each study, and Pivot MDS uses MaxMin selection with 200 pivots. EFS and s-EFS run on one thread.}
\label{tab:spc}
\small
\begin{tabular}{lrrrrrrrrr}
\toprule
dataset & $N$ & SMACOF & Full-SGD & Block $k{=}200$ & Block $k{=}400$ & EFS & s-EFS & SQuaD & Pivot \\
\midrule
\multicolumn{10}{l}{\emph{Small datasets}} \\
Seismic & 646 & 0.0 & $-12.3$ & $-12.0$ & --- & \textbf{\boldmath $-13.0$} & $+5.3$ & $+7.0$ & $+73.3$ \\
SVHN & 732 & 0.0 & $-9.9$ & $-7.1$ & --- & \textbf{\boldmath $-12.9$} & $+2.2$ & $-11.0$ & $+37.1$ \\
HAR & 735 & 0.0 & $-8.4$ & $-4.3$ & --- & \textbf{\boldmath $-9.8$} & $+5.3$ & $-3.4$ & $+44.2$ \\
SMS & 835 & 0.0 & $-0.2$ & $+0.1$ & 0.0 & \textbf{\boldmath $-0.5$} & $+1.7$ & $+1.2$ & $+82.5$ \\
FMD & 997 & 0.0 & $-0.9$ & $+0.6$ & $-0.5$ & \textbf{\boldmath $-1.2$} & $+3.6$ & $+1.2$ & $+35.9$ \\
CNAE-9 & 1{,}080 & 0.0 & $-0.3$ & $+0.2$ & $+0.1$ & \textbf{\boldmath $-0.7$} & $+1.5$ & $+3.8$ & $+92.1$ \\
COIL-20 & 1{,}440 & 0.0 & $-6.3$ & $-5.0$ & $-5.6$ & \textbf{\boldmath $-6.6$} & $+2.5$ & $-0.3$ & $+24.3$ \\
SECOM & 1{,}567 & 0.0 & $-2.9$ & $-0.1$ & $-1.7$ & \textbf{\boldmath $-3.6$} & $+6.3$ & $+3.6$ & $+86.6$ \\
Bank & 2{,}059 & 0.0 & $-3.4$ & $-0.7$ & $-2.1$ & \textbf{\boldmath $-3.6$} & $+12.3$ & $+1.0$ & $+69.8$ \\
Sentiment & 2{,}748 & 0.0 & $-0.4$ & $+0.3$ & $+0.2$ & \textbf{\boldmath $-1.6$} & $+0.8$ & $+1.5$ & $+81.1$ \\
Fashion-MNIST & 3{,}000 & 0.0 & $-8.9$ & $-7.9$ & $-8.6$ & \textbf{\boldmath $-8.9$} & $-2.0$ & $-3.9$ & $+34.1$ \\
HIVA & 3{,}076 & 0.0 & $-7.5$ & 0.0 & $-4.0$ & \textbf{\boldmath $-7.7$} & $+1.8$ & $-2.6$ & $+67.3$ \\
Hatespeech & 3{,}221 & 0.0 & $-2.7$ & $+0.7$ & 0.0 & \textbf{\boldmath $-3.9$} & $+1.7$ & $+0.5$ & $+72.8$ \\
IMDB & 3{,}250 & 0.0 & 0.0 & $+0.2$ & $+0.1$ & \textbf{\boldmath $-0.2$} & $+0.9$ & $+2.7$ & $+35.7$ \\
CIFAR-10 & 3{,}250 & 0.0 & $-7.8$ & $-7.1$ & $-7.6$ & \textbf{\boldmath $-7.9$} & $-0.5$ & $-4.9$ & $+25.8$ \\
Spambase & 4{,}601 & 0.0 & $-7.8$ & $-2.9$ & $-5.0$ & \textbf{\boldmath $-7.9$} & $+7.9$ & $+1.0$ & $+85.9$ \\
Epileptic & 5{,}750 & 0.0 & $-9.6$ & $-1.5$ & $-4.3$ & \textbf{\boldmath $-9.8$} & $+1.3$ & $-5.1$ & $+86.3$ \\
\midrule
\multicolumn{10}{l}{\emph{Large sources}} \\
California housing & 20{,}640 & DNF & 0.0 & $+2.1$ & \textbf{\boldmath $+0.9$} & DNF & $+1.9$ & $+76.2$ & $+94.5$ \\
AG News & 50{,}000 & DNF & 0.0 & $+8.3$ & \textbf{\boldmath $+3.8$} & DNF & $+8.8$ & $+6.7$ & $+17.4$ \\
CIFAR-10 (raw) & 50{,}000 & DNF & 0.0 & $+1.1$ & \textbf{\boldmath $+0.4$} & DNF & $+0.6$ & $+3.1$ & $+29.4$ \\
Fashion-MNIST & 50{,}000 & DNF & 0.0 & $+1.1$ & \textbf{\boldmath $+0.3$} & DNF & $+0.5$ & $+6.9$ & $+78.7$ \\
Feynman manifold & 50{,}000 & DNF & 0.0 & $+0.5$ & \textbf{\boldmath $+0.4$} & DNF & $+1.0$ & $+7.1$ & $+26.2$ \\
MNIST digits & 50{,}000 & DNF & 0.0 & $+6.5$ & \textbf{\boldmath $+1.6$} & DNF & $+9.8$ & $+24.6$ & $+88.8$ \\
PatchCamelyon & 50{,}000 & DNF & 0.0 & $+1.7$ & \textbf{\boldmath $+0.5$} & DNF & $+1.2$ & $+5.1$ & $+71.6$ \\
Tiny-ImageNet & 50{,}000 & DNF & 0.0 & $+8.7$ & \textbf{\boldmath $+4.3$} & DNF & $+8.8$ & $+5.5$ & $+28.5$ \\
\bottomrule
\end{tabular}
\end{table*}

\begin{table*}[t]
\centering
\caption{Runtime in seconds per dataset (lower is better). All methods run on one thread; the last two columns repeat EFS and s-EFS on eight threads, with identical embeddings, and are not bolded. Medians over ten seeds on the small datasets and five on the large sources (one for the full sweep, three at $N = 10{,}000$); the large sources are shown at their largest size. Bold: best in the row at the printed precision. DNF: not run at this size (SMACOF on the large sources; full EFS was only run at $N = 10{,}000$). ---: not applicable, since a budget of $k \cdot N$ updates exceeds the number of pairs for $N < 2k + 1$. SQuaD-MDS uses the single setting of each study, and Pivot MDS uses MaxMin selection with 200 pivots. EFS and s-EFS run on one thread.}
\label{tab:runtime}
\small
\begin{tabular}{lrrrrrrrrrrr}
\toprule
dataset & $N$ & SMACOF & Full-SGD & Block $k{=}200$ & Block $k{=}400$ & EFS & s-EFS & SQuaD & Pivot & EFS 8t & s-EFS 8t \\
\midrule
\multicolumn{12}{l}{\emph{Small datasets}} \\
Seismic & 646 & 0.53 & 0.17 & 0.08 & --- & 3.5 & 0.05 & 0.30 & \textbf{0.01} & 0.81 & 0.01 \\
SVHN & 732 & 0.43 & 0.21 & 0.86 & --- & 5.2 & 0.21 & 1.5 & \textbf{0.10} & 1.2 & 0.04 \\
HAR & 735 & 0.71 & 0.21 & 0.50 & --- & 3.8 & 0.15 & 1.00 & \textbf{0.06} & 0.84 & 0.03 \\
SMS & 835 & 0.36 & 0.29 & 0.51 & 1.0 & 5.0 & 0.14 & 1.0 & \textbf{0.06} & 1.1 & 0.03 \\
FMD & 997 & 1.7 & 0.46 & 1.7 & 3.4 & 7.5 & 0.50 & 2.8 & \textbf{0.25} & 1.6 & 0.08 \\
CNAE-9 & 1{,}080 & 1.0 & 0.50 & 1.1 & 2.1 & 11.6 & 0.32 & 1.9 & \textbf{0.12} & 2.5 & 0.06 \\
COIL-20 & 1{,}440 & 4.6 & 1.7 & 0.79 & 1.6 & 20.0 & 0.37 & 1.6 & \textbf{0.08} & 4.1 & 0.07 \\
SECOM & 1{,}567 & 4.5 & 1.3 & 1.1 & 2.2 & 19.1 & 0.49 & 2.1 & \textbf{0.13} & 3.8 & 0.08 \\
Bank & 2{,}059 & 10.3 & 2.7 & 0.29 & 0.56 & 33.3 & 0.38 & 0.99 & \textbf{0.04} & 5.8 & 0.08 \\
Sentiment & 2{,}748 & 18.4 & 6.8 & 0.77 & 1.5 & 72.1 & 0.80 & 1.9 & \textbf{0.09} & 12.6 & 0.14 \\
Fashion-MNIST & 3{,}000 & 21.6 & 8.7 & 2.7 & 5.4 & 93.4 & 2.0 & 4.8 & \textbf{0.40} & 16.3 & 0.29 \\
HIVA & 3{,}076 & 22.9 & 10.2 & 5.7 & 11.5 & 107 & 4.3 & 12.0 & \textbf{1.4} & 19.4 & 0.57 \\
Hatespeech & 3{,}221 & 25.2 & 11.0 & 0.57 & 1.1 & 98.7 & 0.78 & 1.7 & \textbf{0.07} & 16.1 & 0.15 \\
IMDB & 3{,}250 & 5.6 & 11.9 & 2.7 & 5.3 & 125 & 1.7 & 4.8 & \textbf{0.39} & 20.7 & 0.26 \\
CIFAR-10 & 3{,}250 & 25.7 & 12.6 & 3.8 & 7.7 & 122 & 2.8 & 6.6 & \textbf{0.58} & 20.6 & 0.41 \\
Spambase & 4{,}601 & 48.9 & 29.0 & 0.60 & 1.2 & 259 & 1.4 & 2.1 & \textbf{0.08} & 38.8 & 0.27 \\
Epileptic & 5{,}750 & 78.3 & 55.0 & 1.6 & 3.1 & 449 & 2.4 & 3.9 & \textbf{0.18} & 68.3 & 0.41 \\
\midrule
\multicolumn{12}{l}{\emph{Large sources}} \\
California housing & 20{,}640 & DNF & 767 & 1.6 & 3.1 & DNF & 14.4 & 3.8 & \textbf{0.20} & DNF & 2.4 \\
AG News & 50{,}000 & DNF & 4{,}431 & 27.9 & 55.7 & DNF & 208 & 46.8 & \textbf{4.1} & DNF & 35.1 \\
CIFAR-10 (raw) & 50{,}000 & DNF & 4{,}366 & 178 & 356 & DNF & 801 & 177 & \textbf{29.3} & DNF & 193 \\
Fashion-MNIST & 50{,}000 & DNF & 4{,}351 & 50.4 & 101 & DNF & 351 & 67.0 & \textbf{8.0} & DNF & 59.8 \\
Feynman manifold & 50{,}000 & DNF & 4{,}334 & 3.7 & 7.3 & DNF & 58.3 & 9.0 & \textbf{0.50} & DNF & 9.3 \\
MNIST digits & 50{,}000 & DNF & 4{,}583 & 49.7 & 99.4 & DNF & 355 & 63.9 & \textbf{7.8} & DNF & 62.7 \\
PatchCamelyon & 50{,}000 & DNF & 4{,}307 & 35.5 & 70.9 & DNF & 253 & 53.6 & \textbf{5.4} & DNF & 42.3 \\
Tiny-ImageNet & 50{,}000 & DNF & 4{,}362 & 36.3 & 74.0 & DNF & 264 & 60.0 & \textbf{5.2} & DNF & 40.4 \\
\bottomrule
\end{tabular}
\end{table*}

\section{SQuaD-MDS Implementation and Tuning}
\label{app:squad}

We re-implemented SQuaD-MDS from the authors' released code, vectorized across quartets and verified against their kernel to within $10^{-12}$. It still minimizes its own scale-free quartet objective, not stress; it is compared on stress through the stress-optimal scaling below. Where the paper and the released code differ, we follow the code, which produced the published results: the learning rate decays geometrically rather than as in Robbins--Monro, and there is no momentum. Its code-only option of exaggerating input distances early on is treated as a parameter. We add one safeguard, a cap on each point's displacement per iteration at a multiple of the embedding's root-mean-square radius: quartets of duplicate points otherwise produce near-unbounded steps that eject points from the embedding. The cap changes step lengths only, not the objective, and is likewise a parameter.

On the small datasets, SQuaD-MDS has no default setting suited to stress, so we tuned it once for all datasets. From a grid of 252 settings (100 to 8{,}000 iterations, learning rates 150, 550 and 1{,}500, with and without exaggeration, PCA or random initialization, and no step cap or a cap of 1 or 4), we selected the setting with the lowest stress, averaged over datasets, on five of the ten seeds (42--46), and report it on the other five (47--51), so that the selection does not favour it. The selected setting uses 8{,}000 iterations, learning rate 1{,}500, PCA initialization, no exaggeration and step cap 4. For comparison, the authors' default setting uses 1{,}000 iterations, learning rate 550 and exaggeration.

The study at scale used a smaller grid that fixes the learning rate to 550, PCA initialization and step cap 4, and varies the iteration count (100 to 4{,}000) and exaggeration. As the setting selected on the small datasets is not part of it, we use the closest one: its largest iteration count, 4{,}000, without exaggeration.

\section{Comparison with Pivot MDS}
\label{app:pivot}
\label{sec:eval-pivot}

Pivot MDS~\cite{brandes2007pivot}, the anchor-based method of \autoref{sec:approx}, selects $k$ pivots, builds the $N \times k$ squared-distance matrix, and recovers all coordinates from one double-centring and SVD, without epochs or a learning rate. As a classical-MDS method it fits inner products rather than distances, and places its embeddings at a stress-suboptimal global scale; scoring at the optimal scale (\autoref{sec:setup}) corrects this, with optimal scales of $1.3$ to $17$ on the large sources, and omitting it would inflate its gap several-fold. We ran it with MaxMin pivot selection and 200 pivots, its best single setting in a preliminary sweep, on the same machines, datasets and subsamples as the other methods.

On the large sources (\autoref{fig:spc-p}), Pivot MDS is by far the fastest method, with a median of $3.0$\,s ($5.4$\,s at $N = 50{,}000$), but it reaches a median of $+30\%$ above the best embedding found, against $+0.9\%$ for \blocksgd at $k = 400$, which takes about $13\times$ as long; every other method improves on its stress by a wide margin. On the small datasets it takes a median of $0.1$\,s, $0.02\times$ SMACOF's runtime, at $1.3$--$12.6\times$ SMACOF's stress (median SPC $+70\%$), from COIL-20 ($+24\%$) to CNAE-9 ($+92\%$); per-dataset values are in Tables~\ref{tab:sns}--\ref{tab:runtime}.

Its speed does not come from a cheaper formulation: Pivot MDS performs the same $O(k \cdot N \cdot D)$ distance work as one epoch of \blocksgd, but once rather than once per epoch, and spends most of its time (a median of $91\%$ on the large sources, $81\%$ on the small datasets) in pivot selection, which is as sequential as the SGD kernel. Nor does the diagnostic of \autoref{sec:strain} transfer to it: AG News, among the least embeddable sources ($\mathrm{strain}_2 = 0.08$), is its best case at $1.2\times$ \fullsgd's stress, while California housing ($0.65$) is its worst at $14\times$. This is expected: the gap of \blocksgd is a question of whether a sampled subset of pair constraints determines the layout, whereas that of Pivot MDS is one of how far the strain optimum lies from the stress optimum, and a predictor of one carries no information about the other.

\begin{figure}[H]
    \centering
    \includegraphics[width=\linewidth]{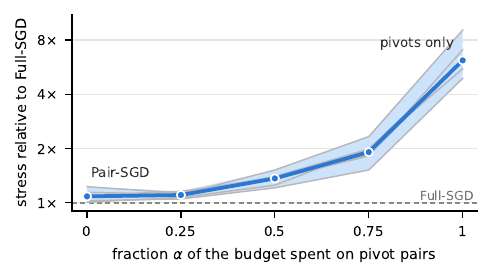}
    \caption{Pivot-restricted vs.\ uniform sampling at a fixed budget ($k = 50$): a fraction $\alpha$ of the updates goes to pivot pairs (pivots chosen in a 10-dimensional PCA subspace), the rest to uniformly drawn pairs, so only the sampling distribution varies. Stress is relative to each dataset's \fullsgd result (median of five seeds); grey lines are the six datasets, the blue line and band their median and range. Stress rises steeply as updates move to pivot pairs.}
    \label{fig:pivot}
\end{figure}

\paragraph*{Pivot-Restricted Sampling:}
This paragraph details the comparison summarized in \autoref{sec:pivot}. In our variant, $k$ pivots are selected once, before optimization, by MaxMin (farthest-point) selection as in Pivot MDS~\cite{brandes2007pivot}. Each epoch then draws $k \cdot N$ pairs of a uniformly chosen point and a uniformly chosen pivot, and applies the update of \autoref{eq:update} to both, exactly as \pairsgd does with uniformly drawn pairs. The two variants therefore perform the same number of updates under the same learning-rate schedule, and differ only in which pairs can be drawn: pivot pairs make up a fraction $2k/(N-1)$ of all pairs, 3--10\% on the datasets below. We compared them on six small datasets (CIFAR-10, CNAE-9, COIL-20, Fashion-MNIST, FMD and HIVA; $N$ from 997 to 3{,}250) at $k = 50$, taking the median over five seeds of the final stress relative to \fullsgd.

At an equal budget, pivot-restricted sampling reaches a final stress $5$--$9\times$ that of \pairsgd on every dataset. We tried three repairs. First, MaxMin in a high-dimensional space tends to pick outliers as pivots, so we selected pivots in a 10-dimensional PCA subspace instead; this lowers stress by only $5$--$31\%$. Second, the gap might reflect a learning rate tuned for uniform sampling; yet at each dataset's best initial rate, pivot restriction stays $5$--$9\times$ above \fullsgd. Third, to separate the sampling distribution from the pivot choice, we spent a fraction $\alpha$ of the budget on pivot pairs and $1-\alpha$ on uniform pairs (\autoref{fig:pivot}). Stress rises from $1.01$--$1.20\times$ that of \fullsgd at $\alpha = 0$ (\pairsgd) to $5.2$--$9.6\times$ at $\alpha = 1$, and is about the same at $\alpha = 0.25$ ($1.05$--$1.16\times$): a small share of pivot pairs does no harm, but relying on them does.

\section{SMACOF from a Classical Initialization}
\label{app:classical}

\begin{figure*}[t]
    \centering
    \includegraphics[width=\linewidth]{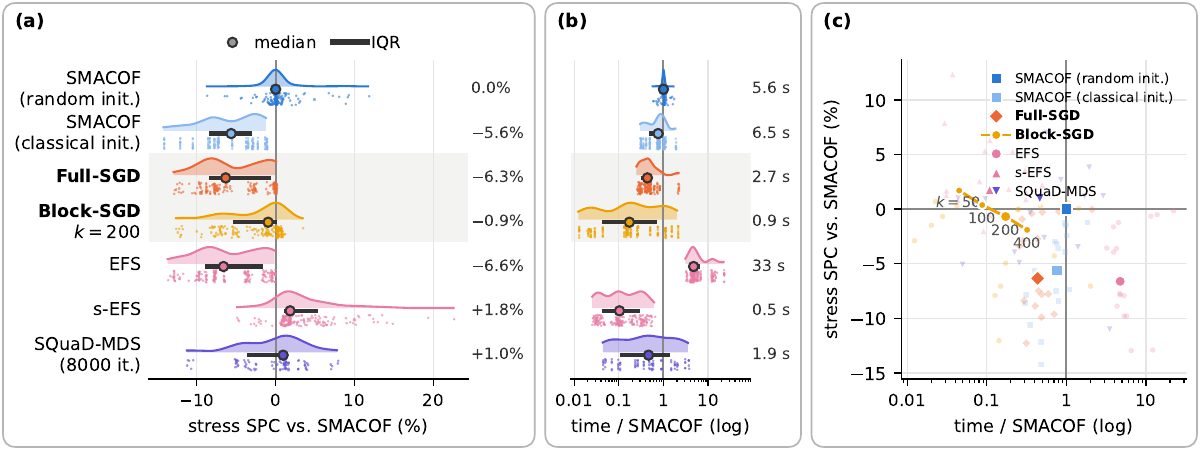}
    \caption{Figure~\ref{fig:spc-o} with SMACOF from a classical-MDS initialization added (light blue). Stress and runtime remain relative to SMACOF from a random initialization.}
    \label{fig:classical}
\end{figure*}

Our main comparison starts SMACOF from a random initialization rather than from a classical-MDS initialization, for two reasons: our own solvers also start from a random initialization, so that the comparison isolates the optimizer rather than the starting point, and random initialization is the default of every released version of \texttt{scikit-learn} at the time of writing. For reference, we ran SMACOF from a classical initialization on all 17 small datasets as well, with ten seeds and otherwise unchanged settings (\autoref{fig:classical} and \autoref{tab:classical}).

\paragraph*{Stress:}
A classical initialization largely closes SMACOF's gap. It lowers SMACOF's stress on all 17 datasets, by a median of $5.6\%$ and by $10$--$14\%$ on Seismic, SVHN and HAR, the datasets on which random-init SMACOF is weakest, and its stress is then on par with \fullsgd's. Comparing medians per dataset, \fullsgd is lower on 7 of the 17 datasets and higher on the other 10, within $0.7\%$ in the median, between $1.3\%$ lower (Epileptic) and $4.8\%$ higher (SVHN); the difference is not significant (Wilcoxon signed-rank, $p = 0.24$). That two solvers this different reach the same stress suggests that both find embeddings close to the best attainable, and that random-init SMACOF falls short because of its starting point rather than its update rule. \blocksgd at $k = 200$ reaches a median stress $2.8\%$ above classical-init SMACOF, and up to $7.7\%$ above it (SVHN), with gaps above $5\%$ on SVHN, HAR, HIVA and Epileptic.

\paragraph*{Runtime:}
A good start also lets SMACOF stop early: it converges in a median of 149 iterations, and reaches the 300-iteration cap on one dataset only (HIVA), against 13 from a random initialization. It therefore runs in $0.76\times$ the time of random-init SMACOF, despite the eigendecomposition its initialization adds. \fullsgd, which always runs 30 epochs, is still faster in the median ($0.80\times$ classical-init SMACOF's runtime), but not everywhere: on Fashion-MNIST, CIFAR-10, IMDB and SVHN, where classical-init SMACOF converges in 62--93 iterations, it is faster than \fullsgd. \blocksgd takes a median of $0.31\times$ its runtime, and as little as $0.02$--$0.04\times$ on the larger datasets, but is slower on five of the smallest datasets (SVHN, HAR, SMS, FMD, CNAE-9), where classical-init SMACOF finishes in about a second or less.

\paragraph*{Scaling and Determinism:}
A classical initialization does not change SMACOF's scaling: it adds an eigendecomposition of the $N \times N$ Gram matrix to SMACOF's quadratic time and memory per iteration, and is therefore no more practical at the sizes of \autoref{sec:eval-scale}, where \blocksgd's linear cost matters most. It also makes SMACOF deterministic, which removes its variation across seeds (\autoref{sec:eval-seeds}), but fixes the result to whatever the classical solution leads to; restarts, as SMACOF's former default of several initializations did, are then no longer possible without a different initialization.

\begin{table*}[t]
\centering
\caption{SMACOF from a classical-MDS initialization on the small datasets (medians over ten seeds). Iterations of SMACOF from a random and from a classical initialization (cap 300); stress of classical-init SMACOF relative to random-init SMACOF, and of Full-SGD and Block-SGD ($k = 200$) relative to classical-init SMACOF, as the symmetric percent change of the per-dataset medians (Equation~\ref{eq:spc}; negative: lower); runtime of classical-init SMACOF, and of Full-SGD and Block-SGD relative to it.}
\label{tab:classical}
\small
\begin{tabular}{lrrrrrrrrr}
\toprule
 & & \multicolumn{2}{c}{SMACOF iterations} & \multicolumn{3}{c}{stress (\%)} & \multicolumn{3}{c}{runtime} \\
\cmidrule(lr){3-4} \cmidrule(lr){5-7} \cmidrule(lr){8-10}
 & & random & classical & classical & Full-SGD & Block-SGD & classical & Full-SGD & Block-SGD \\
dataset & $N$ & init. & init. & vs.\ random & vs.\ cl. & vs.\ cl. & (s) & $\div$ cl. & $\div$ cl. \\
\midrule
Seismic & 646 & 300 & 131 & $-12.2$ & $-0.1$ & $+0.2$ & 0.3 & 0.65 & 0.29 \\
SVHN & 732 & 173 & 62 & $-14.2$ & $+4.8$ & $+7.7$ & 0.2 & 1.01 & 4.16 \\
HAR & 735 & 300 & 87 & $-10.6$ & $+2.4$ & $+6.6$ & 0.3 & 0.84 & 2.00 \\
SMS & 835 & 106 & 87 & $-1.3$ & $+1.1$ & $+1.3$ & 0.3 & 0.84 & 1.49 \\
FMD & 997 & 300 & 195 & $-3.0$ & $+2.1$ & $+3.5$ & 1.2 & 0.39 & 1.45 \\
CNAE-9 & 1{,}080 & 166 & 149 & $-1.5$ & $+1.2$ & $+1.7$ & 1.0 & 0.51 & 1.08 \\
COIL-20 & 1{,}440 & 300 & 105 & $-5.6$ & $-0.7$ & $+0.7$ & 1.8 & 0.94 & 0.43 \\
SECOM & 1{,}567 & 300 & 223 & $-3.6$ & $+0.7$ & $+3.5$ & 3.5 & 0.36 & 0.31 \\
Bank & 2{,}059 & 300 & 213 & $-3.2$ & $-0.3$ & $+2.5$ & 7.9 & 0.34 & 0.04 \\
Sentiment & 2{,}748 & 300 & 186 & $-2.4$ & $+2.0$ & $+2.7$ & 18.7 & 0.36 & 0.04 \\
Fashion-MNIST & 3{,}000 & 300 & 67 & $-8.7$ & $-0.2$ & $+0.8$ & 6.5 & 1.34 & 0.42 \\
HIVA & 3{,}076 & 300 & 300 & $-7.3$ & $-0.1$ & $+7.3$ & 24.7 & 0.41 & 0.23 \\
Hatespeech & 3{,}221 & 300 & 263 & $-3.9$ & $+1.2$ & $+4.6$ & 24.2 & 0.45 & 0.02 \\
IMDB & 3{,}250 & 64 & 93 & $-1.2$ & $+1.2$ & $+1.5$ & 10.3 & 1.15 & 0.26 \\
CIFAR-10 & 3{,}250 & 300 & 66 & $-7.9$ & 0.0 & $+0.9$ & 8.0 & 1.58 & 0.48 \\
Spambase & 4{,}601 & 300 & 182 & $-7.5$ & $-0.3$ & $+4.7$ & 36.4 & 0.80 & 0.02 \\
Epileptic & 5{,}750 & 300 & 184 & $-8.4$ & $-1.3$ & $+7.1$ & 62.2 & 0.88 & 0.03 \\
\midrule
median & & 300 & 149 & $-5.6$ & $+0.7$ & $+2.7$ & 6.5 & 0.80 & 0.31 \\
\bottomrule
\end{tabular}
\end{table*}

\section{Embeddings}
\label{app:embeddings}

\begin{figure*}[t]
    \centering
    \includegraphics[width=0.9\linewidth]{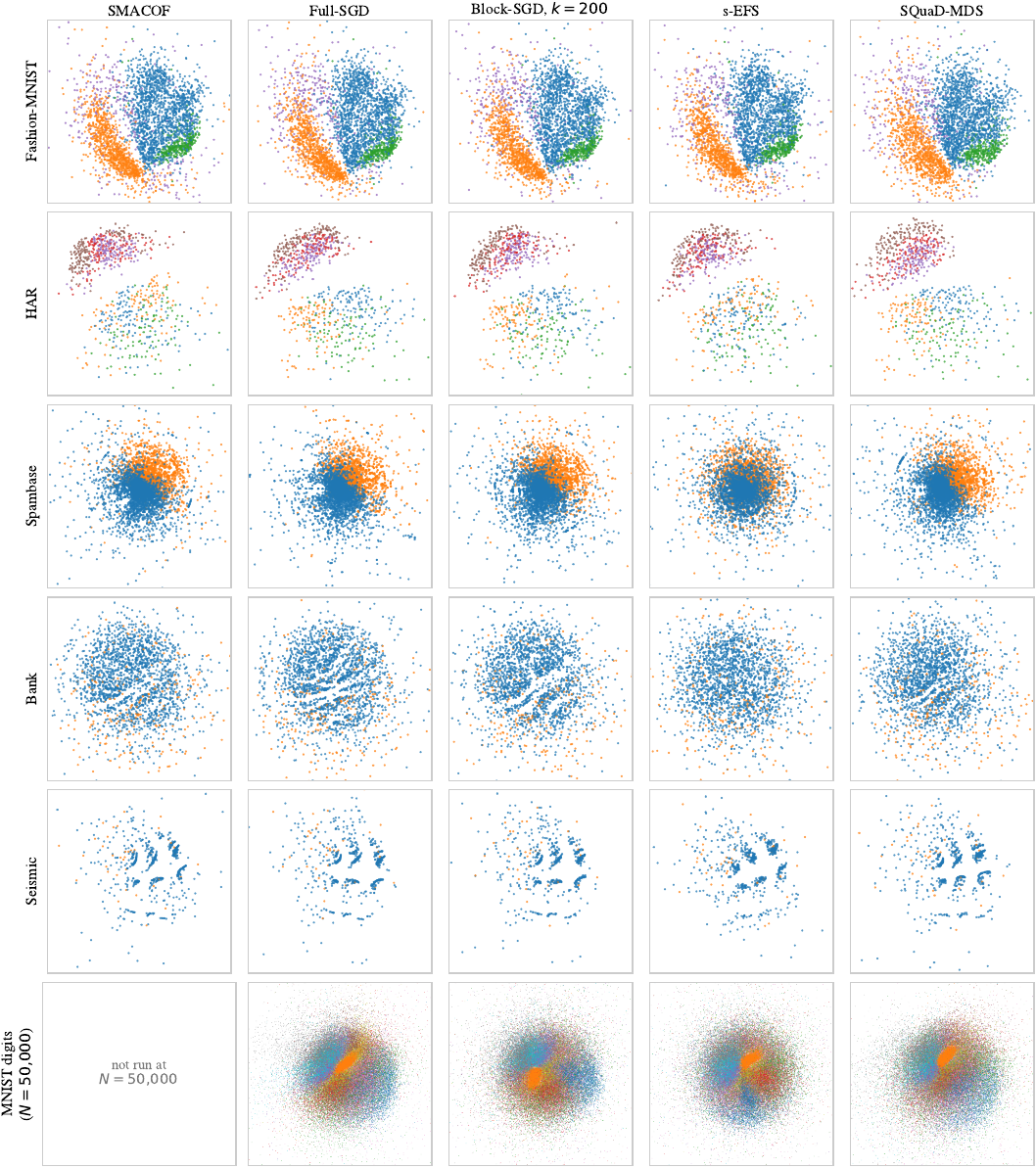}
    \caption{Embeddings of five small datasets and of MNIST digits at $N = 50{,}000$ (seed 42), coloured by class, by SMACOF (random initialization; not run at $N = 50{,}000$), \fullsgd, \blocksgd ($k = 200$), s-EFS and SQuaD-MDS. Each embedding is centred, scaled and aligned by rotation and reflection, to SMACOF or, for MNIST, to \fullsgd; each row shares one view, cropped to the central $99\%$ of its points. Fashion-MNIST uses the class groups of Figure~\ref{fig:teaser}.}
    \label{fig:emb-grid}
\end{figure*}

\autoref{fig:emb-grid} shows the embeddings of five further small datasets by the methods of \autoref{fig:emb-main}, and of MNIST digits at $N = 50{,}000$, where SMACOF is not run, all from seed 42. The layouts agree closely across methods; the clearest difference is on Bank, whose folded structure \fullsgd and \blocksgd reproduce while s-EFS blurs it. On MNIST, the digit 1 forms the same compact band in every embedding, and \blocksgd's layout matches \fullsgd's in about $1/90$ of its runtime ($50$\,s against $4{,}583$\,s). MNIST's labels are the PMLB targets of its fixed subsample; we reproduced the experiment's input exactly, matching $\sum_{i<j} \delta_{ij}^2$ to within $10^{-15}$ at all four sizes. Embeddings by every method on every dataset, including the large sources (without class labels), are provided as additional files with this supplement.

\end{document}